\documentclass[lettersize,journal]{IEEEtran}
\usepackage{amsmath,amsfonts}
\usepackage{algorithmic}
\usepackage{algorithm}
\usepackage{array}
\usepackage[caption=false,font=normalsize,labelfont=sf,textfont=sf]{subfig}
\usepackage{textcomp}
\usepackage{stfloats}
\usepackage{url}
\usepackage{verbatim}
\usepackage{booktabs}
\usepackage{graphicx}
\usepackage{cite}
\usepackage{multirow}
\usepackage[switch]{lineno} 
\usepackage[colorlinks=true, citecolor=blue, linkcolor=red, urlcolor=cyan, pdfborder={0 0 0}]{hyperref}
\usepackage{orcidlink}
\newcommand{\authororcid}[1]{%
    \hspace{0.15em}%
    \raisebox{0.15ex}{\scalebox{0.82}{\orcidlink{#1}}}%
}
\newcommand{\ours}{Rhythm-Aware Spectral Encoding and
Sensitivity-Guided Reconstruction for EEG Representation Learning}
\newcommand{\oursshort}{Bio-MATR}
\definecolor{Garnet}{RGB}{115, 0, 10} 
\definecolor{CitationTeal}{RGB}{0,128,128} 
\begin{document}

\title{\oursshort: \ours}

\author{Xinyuan Hu\authororcid{0009-0003-4829-5442}$^\dag$, Liang Zhang\authororcid{0009-0001-7272-5540}$^\dag$, Han Zhang, Bingxue Du, Bei Zhu, Xuehao Gao, Tao Wei,  Shijie Zhao$^{*}$, Junwei Han,~\IEEEmembership{Fellow,~IEEE}
\thanks{$^\dag$These authors contributed equally to this work. $^{*}$Corresponding author. Email: shijiezhao@nwpu.edu.cn.}
\thanks{
Xinyuan Hu, Liang Zhang, Han Zhang, Bingxue Du, Bei Zhu, Xuehao Gao, Tao Wei,  Shijie Zhao are with the College of Automation, Northwestern Polytechnical University (xinyuanhu@mail.nwpu.edu.cn and  zhangliang\_v@mail.nwpu.edu.cn).
}
\thanks{Junwei Han is with the College of Automation, Northwestern Polytechnical University and also with Chongqing University of Posts and Telecommunications (jhan@nwpu.edu.cn).}
}

\markboth{Submitted to IEEE TRANSACTIONS ON PATTERN ANALYSIS AND MACHINE INTELLIGENCE}%
{Shell \MakeLowercase{\textit{et al.}}: A Sample Article Using IEEEtran.cls for IEEE Journals}


\maketitle
\begin{abstract}
Electroencephalography abnormalities can manifest as transient waveform changes or sustained rhythmic alterations, requiring representations that capture both temporal morphology and spectral structure. Auxiliary reconstruction can help preserve this information, but pointwise errors do not distinguish perturbations according to their effects on temporal and spectral statistics. We propose~\oursshort, a \textmd{Bio}-rhythmic \textmd{M}asked \textmd{A}ttention and \textmd{T}emporal \textmd{R}econstruction framework that uses an asymmetric architecture to couple rhythm-aware spectral encoding with auxiliary temporal reconstruction. Rhythmic Spectral Attention models channel dependencies within neurophysiological frequency bands, while multi-scale residual pathways and Temporal Convolutional Attention preserve and reconstruct waveform details. We introduce a Time--Frequency Consistency objective that combines spectral reconstruction with sensitivity-guided error penalization. The gradients of temporal and spectral dispersion define a subspace in which reconstruction errors receive additional penalties. A local analysis characterizes the resulting control over changes in the time--frequency uncertainty product. On binary epileptiform-event classification with TUEV and classification of Alzheimer's disease and related dementias with APAVA and ADFTD, \oursshort~achieves macro-F1 scores of 92.51\%, 84.27\%, and 50.91\%, exceeding the strongest evaluated baselines by 1.11, 2.34, and 1.75 percentage points, respectively. These results support sensitivity-guided auxiliary reconstruction for EEG classification across heterogeneous abnormality patterns.
\end{abstract}

\begin{IEEEkeywords}
Electroencephalography, Temporal morphology, Spectral structure, Asymmetrical architecture, Sensitivity-guided reconstruction
\end{IEEEkeywords}

\section{\textbf{Introduction}}
\begin{figure}
    \centering
    \includegraphics[width=\linewidth]{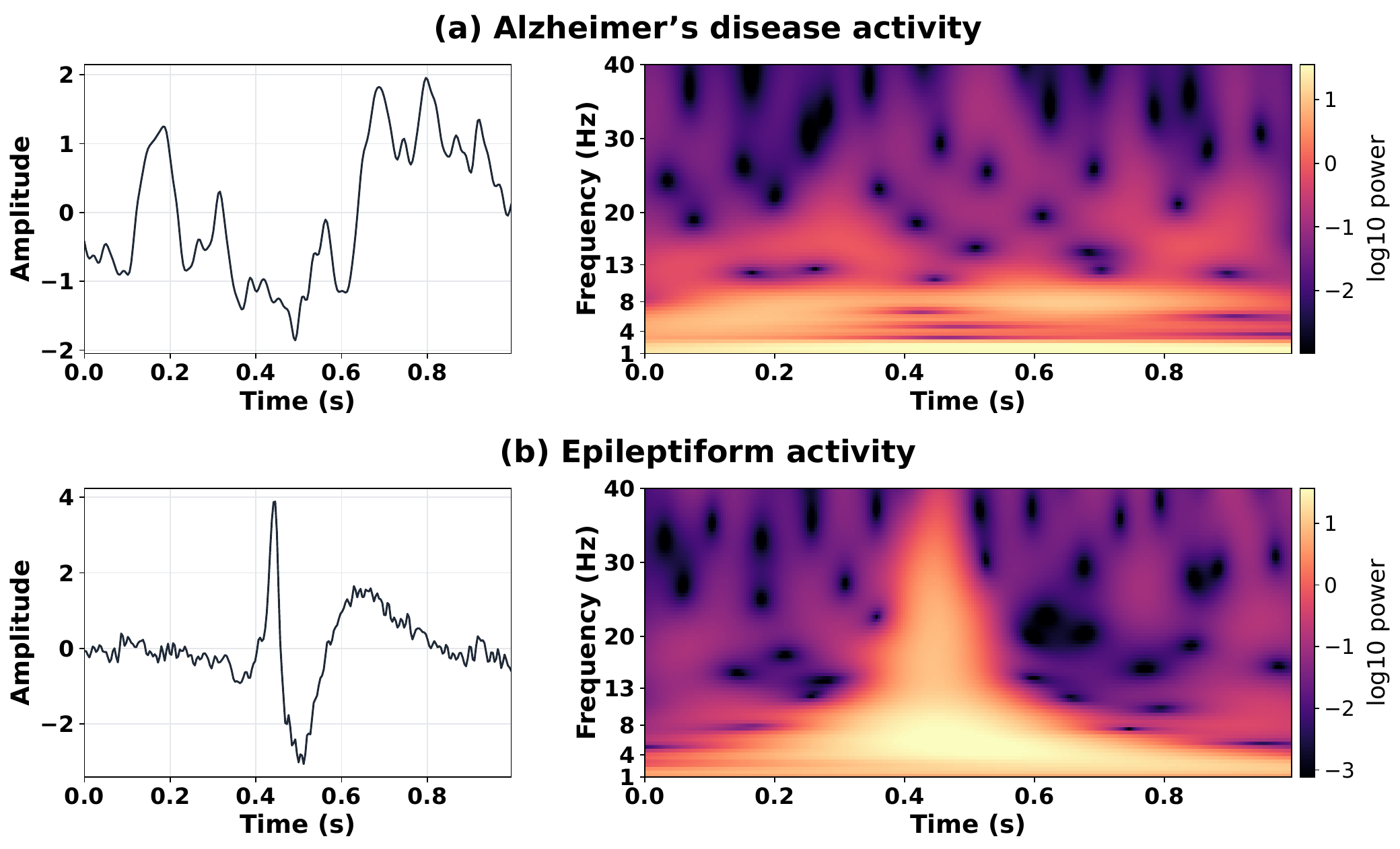}
    \caption{Representative EEG waveforms and corresponding Morlet wavelet power maps for (a) Alzheimer's disease and (b) epileptiform activity, illustrating cross-disorder EEG heterogeneity.}
    \label{fig_eeg_heterogeneity}
\end{figure}

Electroencephalography (EEG) is widely used in neurological assessment owing to its non-invasive acquisition and high temporal resolution. Recent advances in deep learning have substantially improved EEG representation learning~\cite{ref_fair_esi,wang2024medformer,lawhern2018eegnet,SpikeNet}, but the relevant abnormalities vary across neurological conditions. Epileptiform activity may appear as brief spikes and sharp waves~\cite{chen2019eeg}, whereas Alzheimer's disease (AD) is associated with spectral slowing, including increased low-frequency and reduced high-frequency activity~\cite{jeong2004eeg}. Figure~\ref{fig_eeg_heterogeneity} illustrates these differences. Although neither task relies exclusively on temporal or spectral information, their differing characteristics motivate representations that capture both sustained rhythms and localized waveform details. 

Most EEG models operate primarily in either the temporal or spectral domain. Temporal models, including EEGNet, Medformer, PatchTST, iTransformer, and MTST~\cite{lawhern2018eegnet,wang2024medformer,nie2023patchtst,Ref_iTransformer_2024,ref_MTST_2024}, capture waveform dynamics, whereas spectral models, such as CATCH and FreEformer~\cite{wu2025catch,yue2025freeformer}, emphasize frequency-domain characteristics. These \textbf{single-domain modeling} methods limit the complementary information from different domains. SEBSFormer uses a \textbf{feature-level fusion} architecture that combines parallel temporal and spectral streams with high-frequency compensation~\cite{zhang2026sebsformer}. However, fusing separately learned features does not explicitly constrain spectral representations to preserve temporally localized waveform information. Auxiliary waveform reconstruction introduces such a constraint because recovering the input signal from a compressed representation requires the representation to retain information necessary for waveform recovery~\cite{hinton2006reducing,duan2025causal}, thereby motivating an asymmetric design that combines spectral encoding with temporal decoding. The effectiveness of this auxiliary constraint depends critically on the reconstruction objective. Pointwise losses impose identical penalties on equal-magnitude errors, even though these errors may affect temporal and spectral statistics differently. FreDF~\cite{wang2025fredf} additionally penalizes spectral discrepancies, but its reconstruction objective does not explicitly weight errors
according to their local effects on temporal and spectral dispersion. Under a first-order approximation, the gradients of temporal and spectral dispersion specify the directions of greatest local variation in the corresponding statistics~\cite{boyd2004convex}. Incorporating this sensitivity into a tractable reconstruction objective therefore remains a key challenge.

Motivated by these observations, we propose~\textbf{\oursshort}, a \textmd{\textbf{Bio}}-rhythmic \textmd{\textbf{M}}asked \textmd{\textbf{A}}ttention and \textmd{\textbf{T}}emporal \textmd{\textbf{R}}econstruction architecture for EEG representation learning. The proposed framework adopts an asymmetric encoder--decoder design. The encoder employs Rhythmic Spectral Attention (RSA) to model channel dependencies within neurophysiological frequency bands, followed by multi-scale compression that preserves high-frequency residuals. These residuals are integrated with the final encoder representation for classification. The decoder employs Temporal Convolutional Attention (TCA), together with the corresponding encoder features, to reconstruct the input waveform. To supervise reconstruction, \textbf{Sensitivity-Guided Reconstruction (SGR)} penalizes the projection of the reconstruction error onto the subspace spanned by the temporal and spectral dispersion gradients. SGR is aggregated with a frequency-domain reconstruction term to form the \textbf{Time--Frequency Consistency (TFC) objective}, which is jointly optimized with the classification loss. Under local regularity assumptions and sufficiently small error budgets, our analysis characterizes how the SGR constraint governs changes in the time--frequency uncertainty product. Our main contributions are summarized as follows:
\begin{itemize}
\item We propose \textbf{\oursshort}, an asymmetric EEG representation learning framework that couples rhythm-aware spectral encoding with auxiliary temporal reconstruction to jointly model rhythmic structure and waveform morphology.

\item We design sensitivity-guided
reconstruction \textbf{SGR}, which penalizes errors along directions sensitive to temporal and spectral dispersion. Combined with spectral reconstruction, it forms a \textbf{TFC} objective, supported by a local analysis of the SGR constraint.

\item We evaluate~\oursshort~on three EEG datasets spanning two task categories: classification of Alzheimer's disease and related dementias using APAVA and ADFTD, and binary epileptiform-event classification using TUEV. Baseline comparisons and ablation studies assess the contributions of the architecture and reconstruction objective.

\end{itemize}

\section{\textbf{Related Work}}
\subsection{\textbf{Temporal--Spectral EEG Modeling}}
Temporal EEG models learn waveform features through convolution or attention. DeepConvNet combines temporal filtering with spatial convolutions across electrodes~\cite{schirrmeister2017deep}, and subsequent end-to-end decoding studies have further established the effectiveness of principled, jointly optimized spatio-temporal filters under sparse Bayesian frameworks~\cite{sun2023sparsebayesian}. EEGNet uses depthwise and separable convolutions to obtain compact spatiotemporal representations~\cite{lawhern2018eegnet}, while SpikeNet demonstrates the use of deep networks for interictal epileptiform discharge detection~\cite{SpikeNet}. Earlier, convolutional neural networks had already been applied to P300 detection within brain-computer interfaces~\cite{cecotti2011convolutional}, laying a foundation for deep learning based EEG decoding. Attention-based approaches organize temporal context through patches and dependencies among them. In time-series forecasting, PatchTST processes channel-independent temporal patches~\cite{nie2023patchtst}, whereas Crossformer models dependencies across both time and variables~\cite{zhang2023crossformer}. Transformer architectures have also been systematically analyzed for time-series modeling~\cite{wen2023transformersurvey}. Medformer brings cross-channel patching and multi-granularity attention to medical time-series classification~\cite{wang2024medformer}. More recently, EEGiT transforms sequential EEG signals into topology-preserving image-like patches and transfers pretrained Vision Transformers to EEG representation learning~\cite{zhou2026eegit}.

Spectral methods provide explicit representations of oscillatory structure. CATCH partitions the spectrum into patches and learns frequency-specific channel relationships~\cite{wu2025catch}, while FreEformer models cross-variable dependencies over the complex-valued spectrum~\cite{yue2025freeformer}. Localized time--frequency methods include SSTAF, which processes STFT features using spectral and spatial Transformers~\cite{muna2025sstaf}, MViT, which encodes wavelet scalograms for seizure prediction~\cite{hussein2022mvit}, and ScatterFormer, which combines scattering representations with attention for epileptiform discharge detection~\cite{zheng2023scatterformer}. D$^2$-FOSA further introduces frequency-oriented spatiotemporal modeling to capture oscillatory patterns and long-range dependencies for EEG-to-image reconstruction~\cite{yu2026d2fosa}. SEBSFormer combines temporal and spectral streams through high-frequency compensation, multi-scale temporal attention, and graph-guided fusion~\cite{zhang2026sebsformer}. In contrast, our framework couples rhythm-aware spectral encoding with auxiliary temporal reconstruction, with multi-scale residual features contributing directly to classification.

\subsection{\textbf{Reconstruction Objectives for EEG Learning}}
Reconstruction provides supervision for EEG representations beyond class labels. CBraMod learns representations through masked EEG patch reconstruction before downstream decoding~\cite{wang2025cbramod}. More broadly, masked modeling has emerged as a powerful pre-training paradigm for general time-series representation learning~\cite{wu2024simmtm}, which aligns with the reconstruction-based supervision adopted in our framework. Reconstruction-based EEG decoding has also been explored for visual content. Neuro-3D integrates EEG features associated with static and dynamic stimuli and uses them to reconstruct colored 3D objects~\cite{guo2025neuro3d}. Unlike such methods, which reconstruct external visual targets, our framework reconstructs the EEG signal itself to preserve task-relevant physiological structure.

The reconstruction target and objective determine which signal properties receive explicit supervision. Temporal MSE measures pointwise waveform discrepancies, whereas spectral losses constrain frequency-domain differences. FreDF combines both forms of supervision for time-series forecasting~\cite{wang2025fredf}. Recent EEG studies further refine reconstruction supervision through frequency balancing or structural constraints. FAME addresses low-frequency bias by standardizing reconstruction targets within predefined frequency bands and equally weighting band-specific losses~\cite{yu2026fame}. MANAS-2 combines waveform and spectral-band targets with ConRec, which penalizes RMS-energy differences between adjacent short windows~\cite{kulkarni2026manas2}. These approaches emphasize the distribution of supervision across frequencies or the local energy structure of reconstructed signals. In contrast, SGR uses temporal and spectral dispersion gradients to identify a signal-dependent subspace and imposes additional penalties on reconstruction errors projected onto this subspace.

\begin{figure*}[!t]
    \centering
    \includegraphics[width=\textwidth]{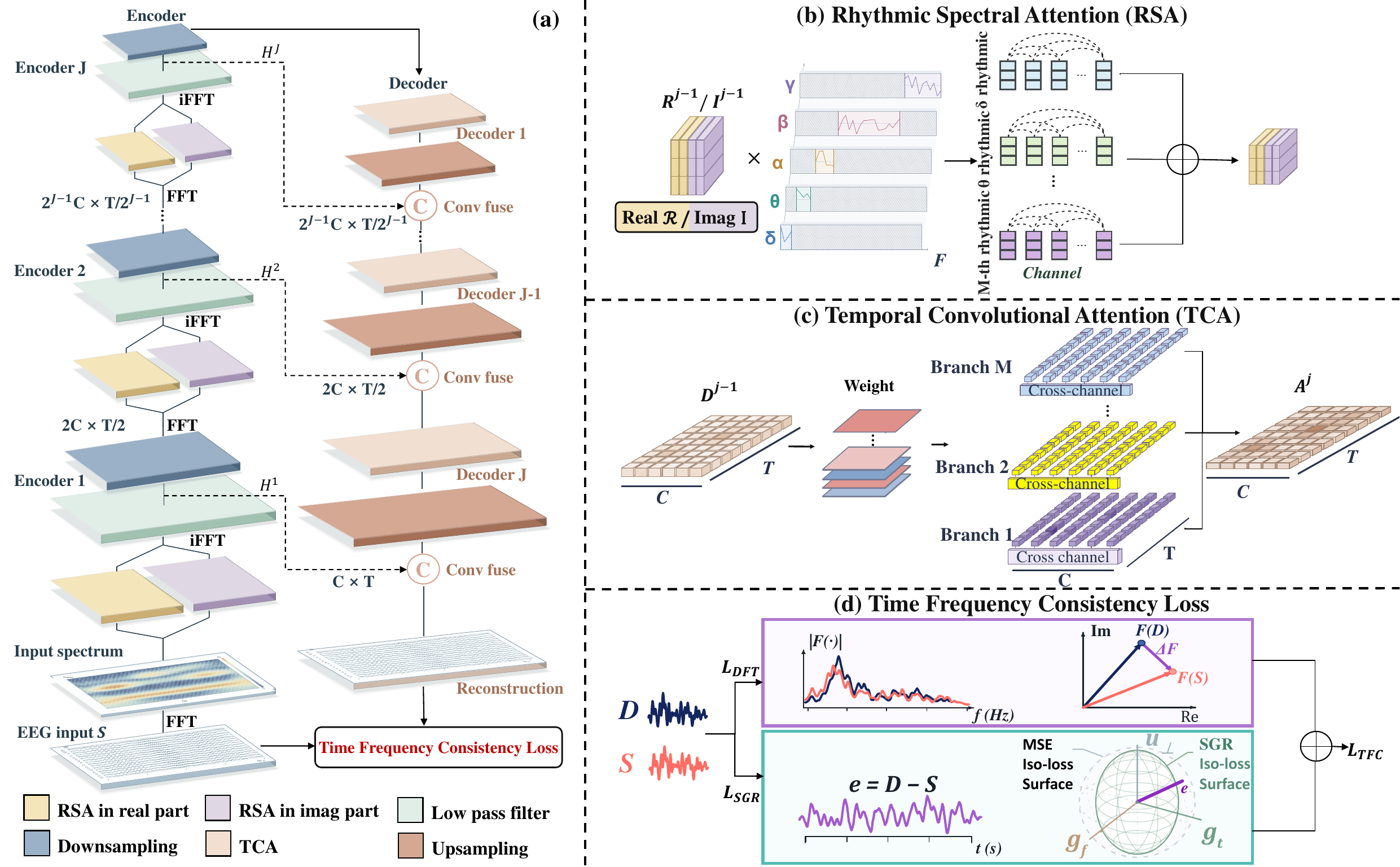}
     \caption{(a) Overall architecture of~\oursshort, an asymmetric time--frequency encoder-decoder comprising three components: (b) Rhythmic Spectral Attention (RSA) in the encoder, (c) Temporal Convolutional Attention (TCA) in the decoder, and (d) the Time--Frequency Consistency (TFC) loss for joint optimization of the framework.
     }
    \label{model_struction}
\end{figure*}

\section{\textbf{Problem Formulation}}

Given a multichannel EEG segment $\mathbf{S}\in\mathbb{R}^{C\times T}$, where $C$ is the number of electrodes and $T$ the number of time samples, our main goal is to predict its label $y\in\{1,\ldots,K\}$, with $K$ denoting the number of classes. Meanwhile, inspired by advanced works in multivariate analysis~\cite{duan2025causal} and by the demonstrated efficacy of reconstruction-based auxiliary tasks in self-supervised EEG learning~\cite{chien2025maeeg}, we set an auxiliary goal of reconstructing the input segment as $\mathbf{D}\in\mathbb{R}^{C\times T}$. This goal provides an additional constraint on representation learning, a principle aligned with recent advances in EEG foundation models~\cite{anonymous2025subject}, and offers an interpretable means of analyzing why the model predicts the label $y$, as direct reconstruction helps preserve salient signal details.

Based on these two goals, we propose a novel framework, termed~\oursshort, which is built upon a novel objective function. The model learns features that capture both rhythmic patterns and localized waveform details. It outputs classification logits $\mathbf{Y}\in\mathbb{R}^{K}$ and, during training, reconstructs the input as $\mathbf{D}$. Classification is the primary task, whereas reconstruction serves as an auxiliary constraint on representation learning.

\section{\textbf{Methodology}}

Figure~\ref{model_struction} (a) illustrates the architecture of~\oursshort. The encoder integrates Rhythmic Spectral Attention (RSA) with multi-scale compression to learn rhythm-aware representations and preserve high-frequency residuals. The decoder combines Temporal Convolutional Attention (TCA) with encoder features to reconstruct the input waveform. The framework is jointly optimized using the classification loss and the Time--Frequency Consistency (TFC) objective, which combines sensitivity-guided and spectral reconstruction terms. For classification, the final encoder output and residual features are pooled and concatenated.

\subsection{\textbf{Bio-rhythmic Masked Encoder}}
Distinct neural rhythms correspond to distinct EEG representations and are implicated in neurological disorders~\cite{weiss2023neuromodulation}. Therefore, we design an adaptive bio-rhythmic masked encoder to extract features within specific frequency bands and, more critically, across bands, leveraging the functional cross-frequency coupling mechanisms that underlie neuronal computation and communication~\cite{canolty2010functional}. The masked encoder paradigm provides an effective framework for learning such representations~\cite{chien2025maeeg}. Our bio-rhythmic masked encoder consists of two main components: rhythmic spectral attention and multi-scale compression.

\subsubsection{\textbf{Rhythmic Spectral Attention}}
\label{method_RSA}
At the $j$-th encoder layer, illustrated in Figure~\ref{model_struction} (b), we apply the FFT~\cite{cooley1965algorithm} along the temporal dimension of the input $\mathbf{E}^{j-1}$, where $\mathbf{E}^{0}=\mathbf{S}\in\mathbb{R}^{C\times T}$ and $j\in\{1,\ldots,J\}$. The resulting complex spectrum is decomposed into real and imaginary components, denoted by $\mathbf{R}^{j-1}$ and $\mathbf{I}^{j-1}$, respectively. RSA jointly processes both components to retain the information contained in the complex spectrum. Because neurological abnormalities often manifest as rhythm-specific spectral alterations, we partition the spectrum into $M$ non-overlapping neurophysiological frequency bands:
\begin{equation}
\mathcal{B}
=
\left\{
\left(
f_{\mathrm{low}}^{m},
f_{\mathrm{high}}^{m}
\right)
\right\}_{m=1}^{M},
\end{equation}
which correspond to commonly used EEG rhythms, including the $\delta$, $\theta$, $\alpha$, low-$\beta$, high-$\beta$ and $\gamma$ bands~\cite{babiloni2016classification,prabhu2024abnormal}. For each spectral component $\mathbf{P}^{j-1}\in\{\mathbf{R}^{j-1},\mathbf{I}^{j-1}\}$, the band-wise masking operation is defined as follows:
\begin{equation}
\hat{\mathbf{P}}_{m,k}^{j-1}
=
\begin{cases}
\mathbf{P}_{k}^{j-1},
&
\text{if }
f_{\mathrm{low}}^{m}
\leq
\phi(k)
<
f_{\mathrm{high}}^{m}.
\\
0,
&
\text{otherwise}.
\end{cases}
\label{eq_bands_num}
\end{equation}
Here, $k$ denotes the frequency-bin index, and $\phi(k)$ maps $k$ to the corresponding physical frequency. This operation produces $M$ band-specific masked spectral features, denoted by $\{\hat{\mathbf{P}}_{m}^{j-1}\}_{m=1}^{M}$.
Subsequently, to extract band-specific spectral features, we treat channels as spectral tokens and apply multi-head attention (MHA)~\cite{Attention_2017} independently within each of the $M$ frequency bands. For the $h$-th attention head, $h\in\{1,\ldots,H\}$, the query, key, and value matrices are computed as follows:
\begin{equation}
\begin{aligned}
\mathbf{Q}_{m,h}
&=
\hat{\mathbf{P}}_{m}^{j-1}
\mathbf{W}_{Q}^{(m,h)},\\
\mathbf{K}_{m,h}
&=
\hat{\mathbf{P}}_{m}^{j-1}
\mathbf{W}_{K}^{(m,h)},\\
\mathbf{V}_{m,h}
&=
\hat{\mathbf{P}}_{m}^{j-1}
\mathbf{W}_{V}^{(m,h)}.
\end{aligned}
\label{eq_qkv}
\end{equation}

The attention output is then calculated as
\begin{equation}
\mathbf{O}_{m,h} =  
\operatorname{softmax}
\left(
\frac{
\mathbf{Q}_{m,h}
\mathbf{K}_{m,h}^{\top}
}{
\sqrt{d}
}
\right)
\mathbf{V}_{m,h},
\label{eq_atten}
\end{equation}
\begin{equation}
\operatorname{MHA}
\left(
\hat{\mathbf{P}_{m}}^{j-1}
\right)
=
\left(
\mathbf{O}_{m,1}
\Vert
\cdots
\Vert
\mathbf{O}_{m,H}
\right)
\mathbf{W}^{O}.
\label{eq_mha}
\end{equation}
Here, $[\cdot \Vert \cdot]$ denotes concatenation, and $\mathbf{\hat{P}}^{j-1}_{m}$ represents the feature projection of the $m$-th frequency band. $\mathbf{W}_Q^{(m,h)}, \mathbf{W}_K^{(m,h)}, \mathbf{W}_V^{(m,h)}$, and $\mathbf{W}^O$ denote learnable weights, while $\sqrt{d}$ serves as a scaling factor to maintain numerical stability. For each frequency band, the processed real and imaginary
components are combined into a complex-valued spectral
representation:
\begin{equation}
\mathbf{S}_{m}^{j}
=
\operatorname{MHA}(\hat{\mathbf{I}}_{m}^{j-1})
\oplus
\operatorname{MHA}(\hat{\mathbf{R}}_{m}^{j-1}),
\end{equation}
where $\oplus$ denotes the combination of the real and
imaginary components into a complex-valued spectrum. The band-wise spectra are then summed and transformed
back into the time domain, followed by a residual connection:
\begin{equation}
\mathbf{Z}^{j}
=
\operatorname{iFFT}
\left(
\sum_{m=1}^{M}\mathbf{S}_{m}^{j}
\right)
+
\mathbf{E}^{j-1}.
\label{eq_E}
\end{equation}

\subsubsection{\textbf{Multi-scale Compression}}
After RSA, the encoder performs multi-scale compression to obtain compact representations and enlarge the temporal receptive field. Directly reducing the temporal resolution may introduce spectral aliasing and attenuate transient high-frequency details in EEG signals. To mitigate this issue,~\oursshort~applies a low-pass decomposition to the RSA-enhanced feature before each compression step. The resulting low-frequency component is used for scale compression, while the high-frequency residual is explicitly retained. Formally, given the RSA-enhanced feature $\mathbf{Z}^{j}$ at the $j$-th encoder layer, the low-frequency component $\mathbf{L}^{j}$ and high-frequency residual $\mathbf{H}^{j}$ are defined as:
\begin{equation}
\mathbf{L}^{j}
=
\mathrm{LPF}
\left(
\mathbf{Z}^{j}
\right),
\quad
\mathbf{H}^{j}
=
\mathbf{Z}^{j}
-
\mathbf{L}^{j},
\label{L-H}
\end{equation}
where $\mathrm{LPF}(\cdot)$ denotes a low-pass filtering operation. The low-frequency component is then compressed by a convolutional block and used as the input to the next encoder layer:
\begin{equation}
\mathbf{E}^{j}
=
\sigma\left(
\mathrm{Conv}_{\mathrm{\epsilon}}
\left(
\sigma\left(
\mathrm{Conv}_{\mathrm{\tau}}(\mathbf{L}^{j})
\right)
\right)
\right).
\label{compression}
\end{equation}
Here, $\mathrm{Conv}_{\mathrm{\tau}}(\cdot)$ denotes a temporal convolution for reducing the temporal resolution, $\mathrm{Conv}_{\mathrm{\epsilon}}(\cdot)$ denotes a channel-expansion convolution for increasing the feature dimension, and $\sigma(\cdot)$ denotes the LeakyReLU activation. This compression step produces a deeper encoder feature while retaining two auxiliary information paths. The high-frequency residuals $\{\mathbf{H}^{j}\}_{j=1}^{J}$ are aggregated as multi-scale discriminative features and fed into the classification head to enhance sensitivity to transient abnormalities. Meanwhile, the high-frequency residual $\mathbf{H}^{j}$ is also passed to the corresponding decoder layer through a skip connection, providing fine-grained waveform information for temporal decoding.

\subsection{\textbf{Asymmetrical Temporal Decoder}}
\label{ASD_decoder}
Motivated by the inherent trade-off between temporal and frequency resolutions~\cite{gabor1946theory}, we complement the spectral encoder with a temporal-domain decoder dedicated to reconstructing waveform morphology. The core of the decoder is a Temporal Convolutional Attention (TCA) module, which follows a ``Lift–Attend–Distill’’ strategy. This strategy is grounded in the demonstrated efficacy of hybrid convolutional-attention architectures for sequence modeling~\cite{bai2021empirical, lin2021temporal}. Specifically, the latent embedding $\mathbf{D}^{0}=\mathbf{E}$ is passed through $J$ stacked decoder layers, each comprising a TCA unit and a temporal refinement block.

\subsubsection{\textbf{Temporal Convolutional Attention}}
As shown in Figure~\ref{model_struction} (c), TCA follows a \textit{Lift--Attend--Distill} strategy. The expansion convolution $\operatorname{Conv}_{\mathrm{\omega}}(\cdot)$ lifts the input $\mathbf{D}^{j-1}$ from a single feature channel to $M$ intermediate channels, matching the number of frequency bands in the encoder. MHA then models dependencies among the expanded features, and the reduction convolution $\operatorname{Conv}_{\mathrm{\upsilon}}(\cdot)$ distills them back to the original feature dimension. With a residual connection, the output is defined as
\begin{align}
\mathbf{A}^{j}
=
\operatorname{Conv}_{\mathrm{\upsilon}}
\left(
\operatorname{MHA}
\left(
\operatorname{Conv}_{\mathrm{\omega}}
\left(
\mathbf{D}^{j-1}
\right)
\right)
\right)
+
\mathbf{D}^{j-1}.
\end{align}

\subsubsection{\textbf{Temporal Refinement}}
Following TCA, linear interpolation restores the temporal resolution, and a reflection-padded one-dimensional convolution refines the upsampled features:
\begin{equation}
\widetilde{\mathbf{A}}^{j}
=
\sigma
\left(
\operatorname{Conv}_{\mathrm{\zeta}}
\left(
\operatorname{In}
\left(
\mathbf{A}^{j}
\right)
\right)
\right).
\end{equation}
The resulting features are concatenated with the encoder features at the corresponding scale and processed by two temporal convolutional layers:
\begin{equation}
\mathbf{D}^{j}
=
\mathcal{F}_{\mathrm{skip}}
\left(
\widetilde{\mathbf{A}}^{j}
\Vert
\mathbf{H}^{J-j+1}
\right),
\label{skip_connection}
\end{equation}
where $\sigma$ denotes the activation function, $\mathcal{F}_{\mathrm{skip}}$ denotes the two-layer temporal refinement operation, and $\Vert$ denotes channel-wise concatenation. Linear interpolation reduces checkerboard artifacts, while reflection padding alleviates boundary discontinuities during waveform reconstruction.
\subsection{\textbf{Overall Training Objectives}}

\begin{algorithm}[t]
    \setlength{\abovedisplayskip}{2pt}
    \setlength{\abovedisplayshortskip}{2pt}
    \setlength{\belowdisplayskip}{2pt}
    \setlength{\belowdisplayshortskip}{2pt}
    \caption{\textbf{Definition of the SGR loss}}
    \label{algorithm:sgr_loss}  
\begin{algorithmic}[1]
\REQUIRE An EEG dataset~$\{(\mathbf{S}_i,y_i)\}_{i=1}^{N}$, where $\mathbf{S}_i\in\mathbb{R}^{C\times T}$ and $f_s$ denotes the sampling frequency. 
    \ENSURE sensitivity-guided reconstruction loss(SGR)
    \STATE For a channel signal $x=[x_0,\ldots,x_{T-1}]
\in\mathbb{R}^{T}$, define the sampling times:
$t_n = \frac{n}{f_s}$, $n=0,\ldots,T-1$
    \STATE Compute the discrete Fourier transform:
    \begingroup
    \[
    \begin{gathered}
    \mathcal K =
    \{-\lfloor T/2\rfloor,\ldots,\lceil T/2\rceil-1\}
    \\[-0.3em]
    \widehat{x}_k \gets
    \sum_{n=0}^{T-1}x_n
    \exp\!\left(-\frac{2\pi\mathrm{i}kn}{T}\right),
    \quad k\in\mathcal K
    \end{gathered}
    \]
    \endgroup
    \STATE Compute the temporal and spectral centroids:
    \[
    \mu_t =
    \frac{\sum_{n=0}^{T-1}t_n|x_n|^2}
         {\sum_{n=0}^{T-1}|x_n|^2},
    \mu_f =
    \frac{\sum_{k\in\mathcal K}f_k|\widehat{x}_k|^2}
         {\sum_{k\in\mathcal K}|\widehat{x}_k|^2},
         f_k = \frac{k f_s}{T}
    \]
    \STATE Compute dispersion in the temporal and spectral domains, along with the corresponding gradients:
        \[
        \sigma_t(x) =
        \sqrt{
        \frac{\sum_{n=0}^{T-1}(t_n-\mu_t)^2|x_n|^2}
             {\sum_{n=0}^{T-1}|x_n|^2}
        },
        g_t(x)=\nabla_x\sigma_t(x)
        \]
        \[
        \sigma_f(x) =
        \sqrt{
        \frac{\sum_{k\in\mathcal K}(f_k-\mu_f)^2|\widehat{x}_k|^2}
             {\sum_{k\in\mathcal K}|\widehat{x}_k|^2}
        },
        g_f(x)=\nabla_x\sigma_f(x)
        \]
    \STATE Construct a subspace and compute an orthonormal basis for it:
    \[ 
    \mathcal{V}
    =
    \operatorname{span}
    \left\{
    \mathbf{g}_t,\mathbf{g}_f
    \right\},
    \qquad
    \mathbf{Q}
    =
    \operatorname{orth}
    \left(
    \left[
    \mathbf{g}_t,\mathbf{g}_f
    \right]
    \right)
    \]
    \STATE Compute the SGR loss:
    \[
    \mathcal{L}_{\mathrm{SGR}}
    =
    \frac{
    \left\|\mathbf{e}\right\|_2^2
    +
    \left\|\mathbf{Q}\mathbf{Q}^{\top}\mathbf{e}\right\|_2^2
    }{
    T+d
    },
    \qquad
    d=\dim(\mathcal{V})
    \]  
\end{algorithmic}
\end{algorithm}

\subsubsection{\textbf{Time-Frequency Reconstruction}}
As the proposed asymmetric framework jointly models temporal and frequency-domain information, its reconstruction objective should impose constraints in both domains. FreDF~\cite{wang2025fredf}, defined as $\mathcal{L}_{\mathrm{fredf}}$ in Eq.~\eqref{eq_fredf}, provides a stable and broadly applicable formulation for joint time--frequency reconstruction~\cite{duan2025causal, zhang2024frequencies}.
\begin{equation}
\label{eq_fredf}
\begin{aligned}
\mathcal{L}_{\mathrm{time}}
&=
\mathrm{MSE}
\left(
\mathbf{D},
\mathbf{S}
\right), \\
\mathcal{L}_{\mathrm{freq}}
&=
\frac{1}{N}
\sum_{i}
\left|
FFT(\mathbf{D}_{i})
-
FFT(\mathbf{S}_{i})
\right|, \\
\mathcal{L}_{\mathrm{fredf}}
&=
(1-\beta)\mathcal{L}_{\mathrm{time}}
+
\beta\mathcal{L}_{\mathrm{freq}}.
\end{aligned}
\end{equation}
Here, $\mathrm{MSE}(\cdot)$ denotes the mean squared error, $|\cdot|$ denotes the magnitude of the complex-valued spectral difference, and $N$ denotes the number of samples used to compute the loss. The coefficient $\beta \in [0,1]$ controls the contribution of the frequency-domain term. However, this objective minimizes numerical discrepancies between the reconstructed and original signals and imposes identical penalties on equal-magnitude errors, even though these errors may affect disease-relevant temporal and spectral statistics differently. We therefore introduce the time--frequency consistency (TFC) loss $\mathcal{L}_{\mathrm{TFC}}$, illustrated in Figure~\ref{model_struction} (d), to jointly preserve waveform morphology and spectral characteristics during reconstruction. As defined in Eq.~\eqref{eq_tfc}, the proposed objective combines the frequency-domain reconstruction loss $\mathcal{L}_{\mathrm{freq}}$ with the sensitivity-guided reconstruction (SGR) loss $\mathcal{L}_{\mathrm{SGR}}$:
\begin{equation}
\label{eq_tfc}
\begin{aligned}
\mathcal{L}_{\mathrm{TFC}}
&=
(1-\beta)\mathcal{L}_{\mathrm{SGR}}
+
\beta\mathcal{L}_{\mathrm{freq}}.
\end{aligned}
\end{equation}
Here, $\beta\in[0,1]$ controls the relative contributions of the two loss terms. The SGR loss defined in Algorithm~\ref{algorithm:sgr_loss} is motivated by the continuous-time form of the Gabor uncertainty principle~\cite{gabor1946theory}, which states that
\begin{equation}
\label{gabor_limit}
    \Delta_t\Delta_f\geq \frac{1}{4\pi}.
\end{equation}
Here, $\Delta_t$ and $\Delta_f$ denote the effective duration and the effective frequency width, respectively. The parameters $\sigma_t$ and $\sigma_f$ defined in Algorithm~\ref{algorithm:sgr_loss} are the discrete counterparts of $\Delta_t$ and $\Delta_f$. Based on the principle stated in Eq.~\eqref{gabor_limit}, we prove that the proposed TFC loss provides tighter local control than FreDF; the derivation is presented as follows.

\begin{algorithm}[t]
\caption{\textbf{Time-Frequency Statistical Analysis}}
\label{algorithm:gabor_computation}
\begin{algorithmic}[1]
\REQUIRE An EEG dataset~$\{(\mathbf{S}_i)\}_{i=1}^{N}$, where $\mathbf{S}_i\in\mathbb{R}^{C\times T}$. Signal reconstruction is optimized using
$\mathcal{L}_{\eta}=\frac{\|\mathbf{e}\|_2^2+\eta\|\mathbf{P}_{\mathcal{V}}\mathbf{e}\|_2^2}{T+\eta d}\le\ell,\mathcal{L}_{0}
=
\mathcal{L}_{\mathrm{time}},
\mathcal{L}_{1}
=
\mathcal{L}_{\mathrm{SGR}}$.
\ENSURE Separation margins $\{\Delta_{i,c}\}$ between $\mathcal{L}_{\mathrm{time}}$ and $\mathcal{L}_{\mathrm{SGR}}$
\FOR{each sample--channel pair $(i,c)$}
    \STATE $x\gets\mathbf{S}_i[c,:]$,
    $\Phi(x)\gets\sigma_t(x)\sigma_f(x)$
    \STATE $\mathbf{g}_t\gets\nabla_x\sigma_t(x)$,
    $\mathbf{g}_f\gets\nabla_x\sigma_f(x)$
    \STATE $\mathbf{g}\gets
    \sigma_f(x)\mathbf{g}_t+
    \sigma_t(x)\mathbf{g}_f$,
    $G\gets\|\mathbf{g}\|_2$
    \STATE $d\gets\operatorname{rank}
    [\mathbf{g}_t,\mathbf{g}_f]$
    
    \FOR{$\eta\in\{0,1\}$}
        \STATE Compute the bounds on the supremum $\Phi_{\mathrm{sup},i,c}^{(\eta)}$:
        \STATE $\rho_\eta^2\gets
        \frac{(T+\eta d)\ell}{1+\eta}$,
        $R_\eta^2\gets(T+\eta d)\ell$
        \STATE $\underline{\Phi}_{i,c}^{(\eta)}
        \gets\Phi(x)+G\rho_\eta-
        \frac{H_{i,c}}{2}\rho_\eta^2$
        \STATE $\overline{\Phi}_{i,c}^{(\eta)}
        \gets\Phi(x)+G\rho_\eta+
        \frac{H_{i,c}}{2}R_\eta^2$
    \ENDFOR
    
    \STATE $\Delta_{i,c}\gets
    \underline{\Phi}_{i,c}^{(0)}
    -
    \overline{\Phi}_{i,c}^{(1)}$
\ENDFOR
\end{algorithmic}
\end{algorithm}

\subsubsection{\textbf{Time-Frequency Analysis for TFC and FreDF}}
\label{TFC_analysis}
For discrete EEG segments, a shift of in-band power toward higher absolute frequencies and a greater temporal dispersion of the energy of a segment caused by the smearing of an epileptiform spike will increase $\sigma_t$ and $\sigma_f$. This is grounded in the time-frequency analysis of EEG signals, which provides a closer interpretation of neurophysiological mechanisms~\cite{dellacqua2022eeg}. The EEG signal itself originates from the summation of extracellular fields generated by synchronized neuronal currents, whose dynamic spectral properties form the basis for such analysis~\cite{buzsaki2012origin}.
 By imposing an additional penalty on the reconstruction errors along the directions of greatest first-order change in these statistics, given by the gradients in Algorithm~\ref{algorithm:sgr_loss}, the TFC loss helps preserve disease-relevant EEG features during reconstruction. We further compare the proposed TFC loss with the FreDF loss from a theoretical perspective, as defined in Eq.~\eqref{eq_tfc} and Eq.~\eqref{eq_fredf}, respectively. The two objectives share the same frequency-domain reconstruction term and differ only in the use of $\mathcal{L}_{SGR}$ and $\mathcal{L}_{time}$. We develop the time--frequency analysis procedure presented in Algorithm~\ref{algorithm:gabor_computation} to examine the difference in the time--frequency uncertainty product $\sigma_t \sigma_f$ between reconstructions constrained by $\mathcal{L}_{SGR}$ and $\mathcal{L}_{time}$. This analysis characterizes the theoretical advantage of TFC in controlling reconstruction errors along the time--frequency-sensitive directions.


Following Algorithm~\ref{algorithm:gabor_computation}, we compare
$\mathcal{L}_{\mathrm{time}}$ and $\mathcal{L}_{\mathrm{SGR}}$
for the same reference signal $x$ at a common reconstruction loss
threshold $\ell$. Assume that $\Phi$ is twice continuously differentiable in a neighborhood of the closed ball $\overline{B}_r(x)$ and satisfies
\begin{equation}
\|\nabla^2\Phi(z)\|_{\mathrm{op}}\le H,
\qquad \forall\,\|z-x\|_2\le r,
\end{equation}
where $H$ is a finite upper bound on the Hessian norm
within this neighborhood. For each sample--channel pair $(i,c)$, we denote the corresponding bound by $H_{i,c}$ in Algorithm~\ref{algorithm:gabor_computation}.
For $G>0$ and $d<T$, a sufficiently small $\ell$ ensures
that the admissible perturbations remain within $\overline{B}_r(x)$
and that $\Delta_{i,c}>0$,
implying that the supremum of time--frequency uncertainty
is strictly lower under SGR than under
MSE. SGR therefore provides tighter local control over the worst-case
time--frequency uncertainty of reconstructed EEG signals, providing a local theoretical basis for joint time--frequency constraints in auxiliary reconstruction.

\subsubsection{\textbf{Classification Logits}}
The classification branch aggregates the final latent embedding from the encoder and the high-frequency residuals from multiple scales, and concatenates them into a unified discriminative representation:
\begin{equation}
\mathbf{P}
=
\left[
\mathrm{\varrho}(\mathbf{E})
\Vert
\mathrm{\varrho}(\mathbf{H}^{1})
\Vert
\cdots
\Vert
\mathrm{\varrho}(\mathbf{H}^{J})
\right],
\label{classification embedding}
\end{equation}
where $\mathbf{E}$ denotes the final latent embedding, $\mathbf{H}^{j}$ denotes the high-frequency residual from the $j$-th encoder layer, $\mathrm{\varrho}(\cdot)$ denotes a linear projection module consisting of flattening, linear transformation and GELU activation.

The classification logit $Y$ is then computed from the embedding $\mathbf{P}$ through a fully connected layer:
$
\mathbf{Y}
=
\mathrm{FC}
\left(
\mathbf{P}
\right)
$,
where $\mathrm{FC}(\cdot)$ denotes the fully connected classification layer.
\subsubsection{\textbf{Overall Objectives}}
Finally, to jointly optimize disease discrimination and time-frequency consistency in reconstruction,~\oursshort~is trained with the following objective:
\begin{equation}
\mathcal{L}_{\mathrm{total}}
=
\mathcal{L}_{\mathrm{CE}}
\left(
\mathbf{Y},
\mathbf{y}
\right)
+
\alpha
\cdot
\left[(1-\beta)\mathcal{L}_{\mathrm{SGR}}
+
\beta\mathcal{L}_{\mathrm{freq}}\right], 
\label{L_total}
\end{equation}
where $\mathcal{L}_{\mathrm{CE}}(\cdot)$ denotes the cross-entropy loss for classification~\cite{baum1988supervised}, $\mathbf{Y}$ is the predicted classification logit, and $\mathbf{y}$ is the ground-truth label corresponding to the input signal $\mathbf{S}$. The coefficient $\alpha$ is a weighting hyperparameter that balances the classification objective and the auxiliary reconstruction constraint.

\section{\textbf{Experiments and Results}}

\subsection{\textbf{Experimental Setup}}

\subsubsection{\textbf{Datasets and Preprocessing}}
\label{sec_dataset_description}
We evaluate Bio-MATR on three public EEG datasets: \textbf{APAVA}~\cite{escudero2006analysis}, \textbf{ADFTD}~\cite{miltiadous2023dataset} and \textbf{TUEV}~\cite{harati2015improved}. Table~\ref{tab:dataset_statistics} summarizes their characteristics and data splits. Further details of each dataset
are provided below.
\begin{table}[!htp]
\centering
\caption{Statistics of the three EEG datasets. Ch. denotes the number of channels.}
\small
\setlength{\tabcolsep}{3.5pt}
\renewcommand{\arraystretch}{1.15}
\begin{tabular}{c|c|c|c|c|c|c}
\toprule
\textbf{Dataset} &
\textbf{Ch.} &
\textbf{Length} &
\textbf{Train} &
\textbf{Val} &
\textbf{Test} &
\textbf{Classes} \\
\midrule
ADFTD & 19 & 256 & 40,446 & 14,658 & 14,648 & 3 \\
APAVA & 16 & 256 & 3,123 & 1,413 & 1,431 & 2 \\
TUEV  & 16 & 256 & 8,043 & 1,617 & 3,427 & 2 \\
\bottomrule
\end{tabular}
\label{tab:dataset_statistics}
\end{table}
\textbf{APAVA} contains 12 AD subjects and 11 HC subjects. For each subject, the EEG recordings comprise several 5-second
trials with 16 channels and 1,280 samples per channel. Following Medformer~\cite{wang2024medformer}, we standardize each trial and segment it into 9 half-overlapping samples, resulting in 5,967 one-second samples. Each sample has a subject ID to indicate its originating subject. To ensure a fair comparison and evaluate generalization to unseen subjects, we use the same subject-wise split for our model and all baselines. Subjects 15, 16, 19, and 20 are assigned to the
validation set, while subjects 1, 2, 17, and 18 are assigned to
the test set. The remaining subjects form the training set. 

\textbf{ADFTD} is another AD-related EEG dataset, comprising 36 AD subjects, 23 FTD subjects, and 29 HC subjects. All 19-channel trials are downsampled from 500\,Hz to 256\,Hz and partitioned into non-overlapping 1-second windows, with trailing segments shorter than 1 second discarded, yielding 69,752 samples in total. These preprocessing procedures follow recent works~\cite{wang2024medformer,zhang2025iefs}. We adopt a subject-wise splitting protocol with a fixed random seed, allocating 60\%, 20\%, and 20\% of the subjects, along with all of their corresponding samples, to the training, validation, and test sets, respectively.

\textbf{TUEV} is the largest EEG dataset used for interictal epileptiform spike detection. It comprises 368 subjects in total. Based on the preprocessing procedure in
recent works~\cite{yang2023biot,zhang2025iefs}, we formulate \textbf{TUEV} as a binary classification task to determine whether an EEG segment contains epileptiform spikes. The signals were resampled to 256~Hz and then converted into 16 bipolar channels. For each annotated event, a one-second segment was extracted from the annotated start time and standardized channel-wise. Subsequently, we divided the training files into training and validation sets at an 8:2 ratio and used evaluation files as the test set. The same
split was used for our model and all baselines, ensuring subject independence and fairness.

\subsubsection{\textbf{Baselines and Comparison Protocol}}
\label{sec_baseline_description}
We compare~\oursshort~with representative baselines drawn from different categories: the classical EEG convolutional model \textbf{EEGNet}~\cite{lawhern2018eegnet}; the temporal-domain multivariate time-series Transformers \textbf{PatchTST}~\cite{nie2023patchtst}, \textbf{MTST}~\cite{ref_MTST_2024}, and \textbf{iTransformer}~\cite{Ref_iTransformer_2024}; \textbf{Medformer}~\cite{wang2024medformer}, a Transformer model designed for medical time-series classification; the frequency-domain models \textbf{CATCH}~\cite{wu2025catch} and \textbf{FreEformer}~\cite{yue2025freeformer}; and the time--frequency model \textbf{SEBSFormer}~\cite{zhang2026sebsformer}, which employs pretrained LaBraM weights for downstream fine-tuning. For the TUEV dataset, we additionally include \textbf{SpikeNet}~\cite{SpikeNet}, a specialized baseline for epileptiform discharge detection in the temporal domain, which is also implemented on the other two datasets. Collectively, these baselines cover three categories, namely temporal-domain models, spectral-domain models, and time--frequency models, which aligns with the three domains examined by the proposed method~\oursshort. All quantitative comparisons are obtained from our own runs. Whenever official implementations and configurations provided by the authors are available, we adopt them directly; otherwise, we conduct faithful reimplementations. Compatible baselines share the same fixed data split, input format, initialization, and iteration budget.

\subsubsection{\textbf{Evaluation Metrics}}
To comprehensively assess classification performance, we adopt \textbf{accuracy}, \textbf{macro-averaged precision}, \textbf{macro-averaged recall}, \textbf{macro-averaged F1 score}, and \textbf{macro-averaged AUROC}. Each metric captures a complementary aspect of model behavior. \textbf{Accuracy} reflects the overall correctness of predictions across all samples and provides an intuitive summary of global performance. \textbf{Precision} measures the trustworthiness of the positive predictions of the model, that is, the extent to which samples assigned to a class truly belong to it, whereas \textbf{recall} reflects the ability of the model to recover all true instances of each class; this ability is particularly critical in clinical applications where missed patients carry substantial risk. Since precision and recall inherently trade off against each other, the \textbf{F1 score} summarizes their balance in a single value and is sensitive to models that excel in only one of the two. The \textbf{AUROC} further evaluates the capacity of the model to discriminate between classes independently of any decision threshold, thereby distinguishing genuine improvements in separability from mere shifts of the operating point. All class-wise metrics are aggregated by macro-averaging, which assigns equal weight to every class regardless of its sample size. This choice is deliberate: unlike sample-weighted alternatives, macro-averaging is sensitive to performance on minority classes and therefore provides a more rigorous assessment under the class imbalance commonly encountered in clinical cohorts such as those of Alzheimer's disease~\cite{owusuadjei2023imbalanced}.

\subsubsection{\textbf{Experimental Implementations}}
During training, we save the model checkpoint with the best validation F1 score and evaluate its performance on the test set. For APAVA and TUEV, we use a batch size of 32 and two layers in both the encoder and the decoder, whereas the corresponding settings for ADFTD are 128 and three layers. The reconstruction loss weight $\alpha$ is set to 5 for all three datasets, and the mixing coefficient $\beta$ is set to 0.85, 0.5, and 0.95 for APAVA, TUEV, and ADFTD, respectively. These hyperparameters are validated through the extensive ablation studies reported in Section~\ref{encoder_layer} and Section~\ref{alpha and beta}. To ensure reliable statistics, we report the mean and standard deviation across five independent runs with random seeds \{41, 141, 241, 341, 441\} under the same subject-wise data split. All experiments are conducted on 4 NVIDIA RTX 5090 GPUs.

\begin{table}[t]
\centering
\caption{Performance comparison on ADFTD, APAVA, and TUEV. AUROC, accuracy, and F1 are reported as mean $\pm$ standard deviation (\%). P/R gives the mean precision and recall, respectively. Arrows indicate the preferred direction; higher values are better for all metrics. The best and second-best mean results are highlighted in bold and underlined, respectively. SpikeNet$^\dagger$ is a task-specific epilepsy baseline.}
\label{tab:main_results}
\scriptsize
\setlength{\tabcolsep}{2pt}
\renewcommand{\arraystretch}{1.0}

\begin{tabular}{@{}lcccc@{}}
\toprule
\textbf{Model}
& \textbf{AUROC}$(\uparrow)$
& \textbf{Accuracy}$(\uparrow)$
& \textbf{P/R}$(\uparrow)$
& \textbf{F1}$(\uparrow)$ \\
\midrule

\multicolumn{5}{c}{\textbf{ADFTD (3-class)}} \\
\midrule
EEGNet~\cite{lawhern2018eegnet}
& $\underline{69.12 \pm 0.61}$ & $\underline{54.94 \pm 2.49}$ & $49.78/49.00$ & $48.14 \pm 0.97$ \\
SpikeNet~\cite{SpikeNet}
& $63.99 \pm 1.32$ &$46.90 \pm 1.62$& $45.15/45.13$ & $45.03 \pm 1.18$	 \\
PatchTST~\cite{nie2023patchtst}
& $58.93 \pm 1.24$ & $42.28 \pm 0.83$ & $40.80/41.15$ & $40.70 \pm 0.86$ \\
iTransformer~\cite{Ref_iTransformer_2024}
& $66.04 \pm 1.18$ & $51.68 \pm 1.55$ & $46.87/47.10$ & $45.76 \pm 1.11$ \\
MTST~\cite{ref_MTST_2024}
& $58.97 \pm 1.56$ & $41.83 \pm 1.20$ & $41.98/42.74$ & $40.82 \pm 0.86$ \\
Medformer~\cite{wang2024medformer}
& $64.18 \pm 0.82$ & $52.45 \pm 1.08$ & $\underline{50.20}/44.50$ & $42.17 \pm 2.70$ \\
CATCH~\cite{wu2025catch}
& $61.90 \pm 0.72$ & $45.08 \pm 0.82$ & $43.36/43.59$ & $43.37 \pm 0.46$ \\
FreEformer~\cite{yue2025freeformer}
& $62.99 \pm 0.91$ & $47.87 \pm 0.86$ & $44.60/44.65$ & $44.06 \pm 1.05$ \\
SEBSFormer~\cite{zhang2026sebsformer}
& $68.67 \pm 1.83$ & $52.57 \pm 1.78$ & $50.17/\underline{49.07}$ & $\underline{49.16 \pm 3.51}$ \\
\textbf{\oursshort~(Ours)}
& $\mathbf{71.45 \pm 3.29}$ & $\mathbf{56.52 \pm 1.30}$ & $\textbf{51.63}/\mathbf{51.45}$ & $\mathbf{50.91 \pm 1.65}$ \\

\midrule
\multicolumn{5}{c}{\textbf{APAVA (2-class)}} \\
\midrule
EEGNet~\cite{lawhern2018eegnet}
& $\underline{91.35 \pm 1.50}$ & $\underline{83.77 \pm 1.33}$ & $83.71/\underline{80.68}$ & $\underline{81.93 \pm 1.73}$ \\
SpikeNet~\cite{SpikeNet}
& $72.44 \pm 3.91$ & $ 78.04 \pm 2.66$ & $80.24/75.00$ & $75.80 \pm 2.12$ \\
PatchTST~\cite{nie2023patchtst}
& $66.86 \pm 2.36$ & $71.18 \pm 1.84$ & $77.93/65.51$ & $64.51 \pm 3.17$ \\
iTransformer~\cite{Ref_iTransformer_2024}
& $85.59 \pm 1.73$ & $74.55 \pm 1.85$ & $74.78/71.76$ & $72.31 \pm 2.00$ \\
MTST~\cite{ref_MTST_2024}
& $66.16 \pm 3.66$ & $69.77 \pm 2.65$ & $76.04/63.94$ & $62.51 \pm 4.42$ \\
Medformer~\cite{wang2024medformer}
& $83.13 \pm 1.77$ & $77.88 \pm 0.88$ & $80.99/74.17$ & $75.00 \pm 1.04$ \\
CATCH~\cite{wu2025catch}
& $67.27 \pm 0.79$ & $71.63 \pm 1.04$ & $78.46/66.00$ & $65.21 \pm 1.60$ \\
FreEformer~\cite{yue2025freeformer}
& $86.85 \pm 1.61$ & $75.57 \pm 1.15$ & $75.86/72.98$ & $73.51 \pm 1.71$ \\
SEBSFormer~\cite{zhang2026sebsformer}
& $80.42 \pm 5.81$ & $81.01 \pm 5.92$ & $\underline{84.57}/78.34$ & $79.29 \pm 5.19$ \\
\textbf{\oursshort~(Ours)}
& $\mathbf{93.77 \pm 1.61}$ & $\mathbf{85.15 \pm 1.63}$ & $\mathbf{85.81}/\mathbf{83.71}$ & $\mathbf{84.27 \pm 1.63}$ \\

\midrule
\multicolumn{5}{c}{\textbf{TUEV (2-class)}} \\
\midrule
EEGNet~\cite{lawhern2018eegnet}
& $93.24 \pm 0.31$ & $85.09 \pm 0.90$ & $85.50/84.71$ & $84.88 \pm 0.97$ \\
SpikeNet~\cite{SpikeNet}
& $\mathbf{97.91 \pm 0.20}$ & $91.25 \pm 0.45$ & $92.02/90.79$ & $91.10 \pm 0.49$ \\
PatchTST~\cite{nie2023patchtst}
& $96.80 \pm 0.36$ & $90.84 \pm 0.72$ & $91.02/90.67$ & $90.76 \pm 0.78$ \\
iTransformer~\cite{Ref_iTransformer_2024}
& $93.38 \pm 0.29$ & $86.19 \pm 0.46$ & $86.20/86.02$ & $86.08 \pm 0.48$ \\
MTST~\cite{ref_MTST_2024}
& $96.26 \pm 0.37$ & $89.96 \pm 0.72$ & $90.24/89.71$ & $89.85 \pm 0.78$ \\
Medformer~\cite{wang2024medformer}
& $96.65 \pm 0.22$ & $88.73 \pm 0.99$ & $89.67/88.18$ & $88.50 \pm 1.04$ \\
CATCH~\cite{wu2025catch}
& $91.35 \pm 0.31$ & $83.81 \pm 1.53$ & $84.73/83.19$ & $83.44 \pm 1.71$ \\
FreEformer~\cite{yue2025freeformer}
& $91.68 \pm 0.38$ & $84.17 \pm 0.69$ & $84.61/83.74$ & $83.93 \pm 0.80$ \\
SEBSFormer~\cite{zhang2026sebsformer}
& $96.18 \pm 0.64$ & $\underline{91.51 \pm 1.05}$ & $\underline{92.23}/\underline{91.19}$ & $\underline{91.40 \pm 1.12}$ \\
\textbf{\oursshort~(Ours)}
& $\underline{97.82 \pm 0.10}$ & $\mathbf{92.57 \pm 0.28}$ & $\mathbf{92.65}/\mathbf{92.42}$ & $\mathbf{92.51 \pm 0.29}$ \\

\bottomrule
\end{tabular}
\end{table}

\begin{table}[t]
\centering
\caption{Performance of Bio-MATR with different reconstruction objectives on ADFTD, APAVA, and TUEV. AUROC, accuracy, and F1 are reported as mean $\pm$ standard deviation (\%); P/R denotes mean precision and recall. Higher values are better for all metrics. The best and second-best means are highlighted in bold and underlined, respectively. ``None'' denotes classification-only training.}
\label{tab:loss_comparison}
\scriptsize
\setlength{\tabcolsep}{2pt}
\renewcommand{\arraystretch}{1.0}
\begin{tabular}{@{}lcccc@{}}
\toprule
\textbf{Objective}
& \textbf{AUROC}$(\uparrow)$
& \textbf{Accuracy}$(\uparrow)$
& \textbf{P/R}$(\uparrow)$
& \textbf{F1}$(\uparrow)$ \\
\midrule
\multicolumn{5}{c}{\textbf{ADFTD (3-class)}} \\
\midrule
None
& $68.35\pm3.19$ & $53.31\pm3.03$ & $47.56/48.03$ & $47.46\pm4.16$ \\
MSE~\cite{MSE_Loss}
& $69.57\pm2.86$ & $52.44\pm2.23$ & $48.00/48.27$ & $47.63\pm2.37$ \\
DFT~\cite{cooley1965algorithm}
& $\underline{70.97\pm2.37}$ & $54.52\pm2.52$ & $\underline{49.41}/49.56$ & $48.96\pm3.32$ \\
FreDF~\cite{wang2025fredf}
& $70.95\pm1.49$ & $\underline{54.85\pm1.77}$ & $\underline{49.41}/\underline{50.18}$ & $\underline{49.14\pm3.89}$ \\
\textbf{TFC (Ours)}
& $\mathbf{71.45\pm3.29}$ & $\mathbf{56.52\pm1.30}$ & $\mathbf{51.63}/\mathbf{51.45}$ & $\mathbf{50.91\pm1.65}$ \\
\midrule
\multicolumn{5}{c}{\textbf{APAVA (2-class)}} \\
\midrule
None
& $84.60\pm7.27$ & $74.38\pm6.42$ & $75.40/71.56$ & $71.66\pm7.90$ \\
MSE~\cite{MSE_Loss}
& $\underline{92.43\pm1.26}$ & $77.01\pm3.30$ & $\underline{83.28}/72.36$ & $72.86\pm4.53$ \\
DFT~\cite{cooley1965algorithm}
& $88.50\pm1.87$ & $77.29\pm1.58$ & $79.94/74.37$ & $74.70\pm3.47$ \\
FreDF~\cite{wang2025fredf}
& $87.51\pm2.96$ & $\underline{77.82\pm0.32}$ & $80.33/\underline{75.19}$ & $\underline{75.58\pm1.42}$ \\
\textbf{TFC (Ours)}
& $\mathbf{93.77\pm1.61}$ & $\mathbf{85.15\pm1.63}$ & $\mathbf{85.81}/\mathbf{83.71}$ & $\mathbf{84.27\pm1.63}$ \\
\midrule
\multicolumn{5}{c}{\textbf{TUEV (2-class)}} \\
\midrule
None
& $97.56\pm0.18$ & $91.59\pm0.16$ & $91.92/91.29$ & $91.49\pm0.68$ \\
MSE~\cite{MSE_Loss}
& $97.63\pm0.18$ & $91.60\pm0.52$ & $91.96/91.31$ & $91.50\pm0.55$ \\
DFT~\cite{cooley1965algorithm}
& $97.62\pm0.17$ & $92.04\pm0.27$ & $92.17/\underline{91.86}$ & $91.97\pm0.27$ \\
FreDF~\cite{wang2025fredf}
& $\underline{97.68\pm0.14}$ & $\underline{92.13\pm0.56}$ & $\underline{92.44}/\underline{91.86}$ & $\underline{92.04\pm0.58}$ \\
\textbf{TFC (Ours)}
& $\mathbf{97.82\pm0.10}$ & $\mathbf{92.57\pm0.28}$ & $\mathbf{92.65}/\mathbf{92.42}$ & $\mathbf{92.51\pm0.29}$ \\
\bottomrule
\end{tabular}
\end{table}

\subsection{\textbf{Comparative Evaluation}}
\label{sec_compare}

In this section, we conduct comprehensive experiments to demonstrate the superior performance of~\oursshort{} through both quantitative and qualitative analyses. First, a rigorous quantitative comparison against representative baselines is conducted across multiple EEG datasets to demonstrate the superiority of the proposed method in classification performance. Second, the proposed TFC objective is compared with three representative reconstruction loss functions corresponding to the time domain, the spectral domain, and the time--frequency domain, respectively. Third, t-distributed stochastic neighbor embedding (t-SNE)~\cite{van2008visualizing} is applied to several representative models belonging to the aforementioned three domains for comparison with~\oursshort, thereby evaluating the feature modeling capability of~\oursshort.

\subsubsection{\textbf{Quantitative Analysis for EEG modeling Methods}}
\label{sec_quantitative_analysis_methods}
To quantitatively assess the performance of~\oursshort~in EEG time-frequency modeling, we benchmark it against nine state-of-the-art (SOTA) methods described in~\ref{sec_baseline_description} across three EEG datasets. These baselines fall into three categories: EEG temporal modeling, EEG spectral modeling, and EEG time-frequency modeling, which collectively provide representative references in the corresponding domains of EEG analysis~\cite{smith2024review}.
As shown in Table~\ref{tab:main_results}, \oursshort~achieves the best accuracy, precision, recall, and F1 scores on all three datasets. It also attains the best AUROC on APAVA and ADFTD, and the second-best AUROC on TUEV. These results demonstrate the consistent effectiveness of \oursshort~in modeling heterogeneous EEG abnormalities through time-frequency joint modeling across neurological classification tasks.

\subsubsection{\textbf{Quantitative Analysis for Objective Functions}}
In Section~\ref{TFC_analysis}, we have demonstrated the effectiveness of the proposed TFC loss function in achieving local time-frequency control, in comparison with the recent objective function FreDF~\cite{wang2025fredf}. To further substantiate this effect, we conduct extensive experiments to compare TFC with three other objective functions: MSE~\cite{MSE_Loss}, DFT~\cite{cooley1965algorithm}, and FreDF~\cite{wang2025fredf}. These baselines cover the classical reconstruction losses in the temporal and spectral domains, as well as the most recent objective function operating on the joint time-frequency domain. Meanwhile, to evaluate the effect of reconstruction as an auxiliary task, we also conduct experiments without reconstruction. Specifically, we eliminate the influence of the reconstruction objective by removing the decoder defined in Section~\ref{ASD_decoder}.


As shown in Table~\ref{tab:loss_comparison}, the TFC loss achieves the best performance on all datasets, outperforming the settings with MSE~\cite{MSE_Loss}, DFT~\cite{cooley1965algorithm}, and FreDF~\cite{wang2025fredf}. This demonstrates the superior capability of~\oursshort~in optimizing the entire model from a joint temporal-spectral perspective. Additionally, among the models that employ reconstruction, a comparison with the model trained without a reconstruction objective reveals the latter achieves the worst overall performance. These experimental results demonstrate that reconstruction is effective as an auxiliary task for feature learning, and that the proposed TFC loss function outperforms other objective functions in guiding the model to capture local temporal-spectral characteristics.

\begin{table}[h]
\centering
\caption{Cross-subject neighborhood purity (\%) on ADFTD evaluated in the 50 dimensions PCA feature space across different neighborhood sizes $k$.}
\label{tab_adftd_purity}
\setlength{\tabcolsep}{6pt}
\begin{tabular}{lccccc}
\toprule
Model & $k=1$ & $k=5$ & $k=10$ & $k=30$ & $k=50$ \\
\midrule
EEGNet     & 36.93 & 37.44 & 37.11 & 36.37 & 35.89 \\
FreEformer & 28.73 & 29.29 & 29.66 & 30.26 & 30.50 \\
SEBSFormer & 38.64 & 40.27 & 40.64 & 40.34 & 40.12 \\
\textbf{\oursshort} & \textbf{46.05} & \textbf{46.02} & \textbf{45.68} & \textbf{44.79} & \textbf{44.08} \\
\bottomrule
\end{tabular}
\end{table}

\begin{figure}[tp]
    \centering    
    \includegraphics[width=\linewidth]{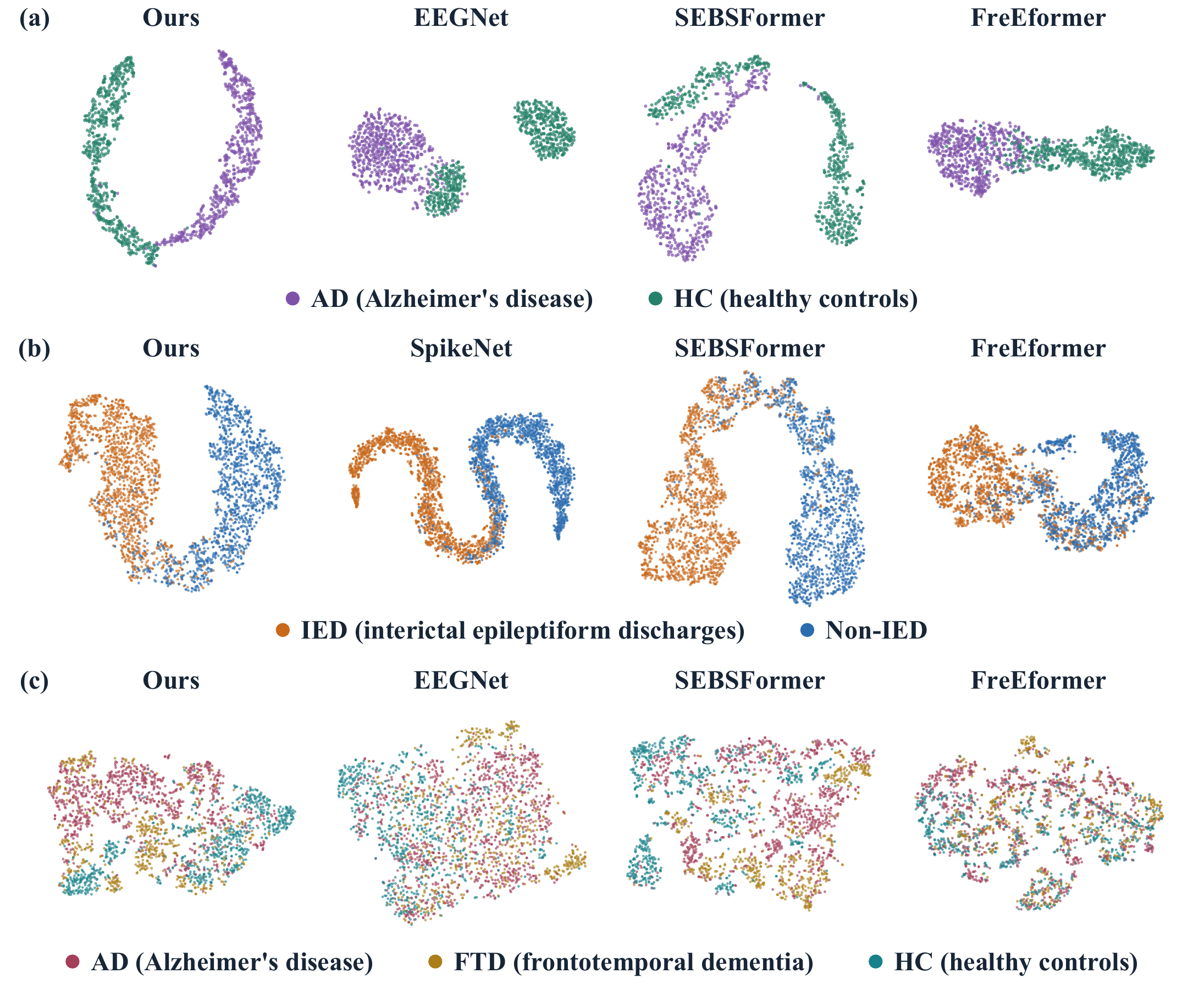}
        \caption{t-SNE visualization of learned EEG representations across (a) APAVA, (b) TUEV, and (c) ADFTD. For each model, features before the classification head are independently reduced to 50 dimensions via PCA and projected into 2D via t-SNE, with points colored by ground-truth labels.
        }
    \label{fig_tsne}
\end{figure}

\subsubsection{\textbf{Qualitative Analysis}}

As demonstrated in Section~\ref{sec_quantitative_analysis_methods}, ~\oursshort~achieves state-of-the-art performance compared with other representative EEG analysis methods, which belong to the temporal, spectral, and time--frequency domains. Here, we further examine the learned feature representations through t-SNE visualization, comparing our method~\oursshort~with the best-performing baseline from each of the three domains, namely EEGNet on APAVA and ADFTD or SpikeNet on TUEV from the temporal domain, FreEformer from the spectral domain, and SEBSFormer from the time--frequency domain. Specifically, we use the same representative test segments within each dataset, with consistent sampling to limit overplotting for all comparison models. We then employ the Barnes--Hut t-SNE~\cite{van2008visualizing,vandermaaten2014accelerating} to visualize the high-dimensional features, which serve as the input to the final linear classification layer of each trained model.

Fig.~\ref{fig_tsne} presents the resulting embeddings, with points colored by ground-truth labels and plotted in a fixed shuffled order to reduce occlusion bias. On APAVA and TUEV, corresponding to AD versus HC and IED versus Non-IED classification, \oursshort~exhibits visually clearer class separation, with relatively cohesive class clusters and limited overlap. In contrast, the baselines exhibit varying degrees of within-class fragmentation and cross-class intermingling. On the more challenging three-class ADFTD dataset, \oursshort~shows less visual intermingling and a more contiguous AD cluster than EEGNet and FreEformer, while exhibiting less within-class fragmentation than SEBSFormer. Nevertheless, overlap remains, and visual inspection of independently fitted two-dimensional t-SNE embeddings alone cannot reliably quantify class separability. We therefore adapt the neighborhood purity metric in~\cite{guo2008twin}. We use the same subject-balanced subset as in the visualization and compute purity directly before the t-SNE projection:
\begin{equation}
\label{eq_purity}
\mathrm{Purity}_k = \frac{1}{N}\sum_{i=1}^{N}\frac{1}{k}\sum_{j \in \mathcal{N}_k^{\mathrm{cross}}(i)} \mathbb{I}(y_j = y_i),
\end{equation}
where $N$ is the number of evaluated test windows, $y_i$ denotes the ground-truth class label of segment $i$, $\mathbb{I}(\cdot)$ is the indicator function, and $\mathcal{N}_k^{\mathrm{cross}}(i)$ represents the set of $k$ nearest neighbors of segment $i$ under Euclidean distance retrieved strictly from other subjects, so that the score measures subject-invariant disease discriminability rather than subject-specific clustering. As summarized in Table~\ref{tab_adftd_purity}, \oursshort{}~consistently outperforms all baselines across $k \in \{1, 5, 10, 30, 50\}$. These qualitative studies have demonstrated the superior feature-extraction capability of~\oursshort.


\begin{figure*}[t]
    \textit{}  
    \centering
    \includegraphics[width=\linewidth]{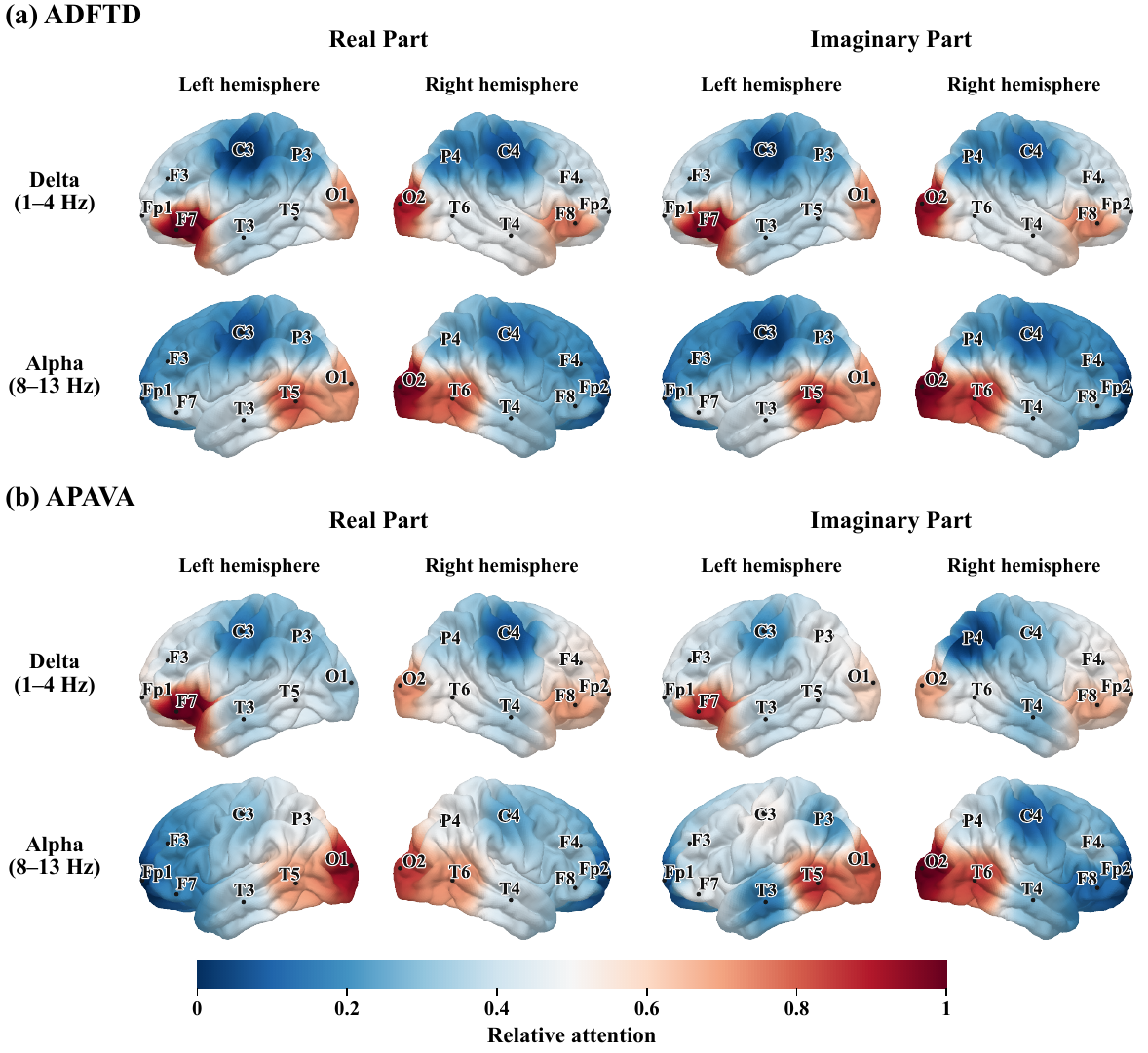}
    \caption{Spatial distributions of channel attention derived from the real and imaginary components in the delta (1–4 Hz) and alpha (8–13 Hz) bands for (a) ADFTD and (b) APAVA. Channel-wise attention scores are spatially interpolated onto a standard cortical surface for visualization in left and right lateral views. Attention scores are jointly normalized to [0, 1] across the real and imaginary components within each frequency band and dataset. Warmer and cooler colors indicate relatively higher and lower attention scores, respectively.
    }
    \label{fig_attention_input_composite}
\end{figure*}

\begin{figure}[tp]
    \centering    
    \includegraphics[width=\linewidth]{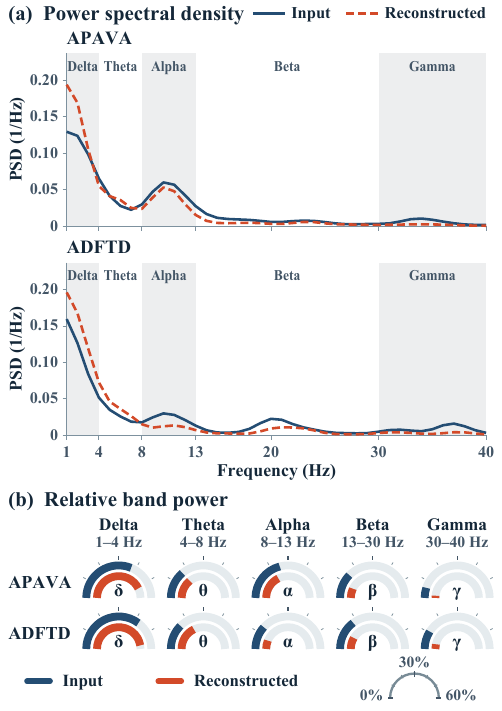}
        \caption{Comparison of input and reconstructed EEG spectra at the O2 channel for participants from the APAVA and ADFTD datasets. In each subfigure, the upper and lower rows show APAVA and ADFTD, respectively. (a) Power spectral density of z-score-normalized input and reconstructed signals, with alternating shaded regions indicating the five frequency bands.  (b) Relative band power expressed as a percentage of total power over 1–40 Hz. Blue and orange denote the input and reconstruction, respectively, with all semicircular arcs sharing a common 0–60\% scale. 
        }
    \label{fig_ADFTD_spectral}
\end{figure}

\begin{figure}[tp]
    \centering    
    \includegraphics[width=\linewidth]{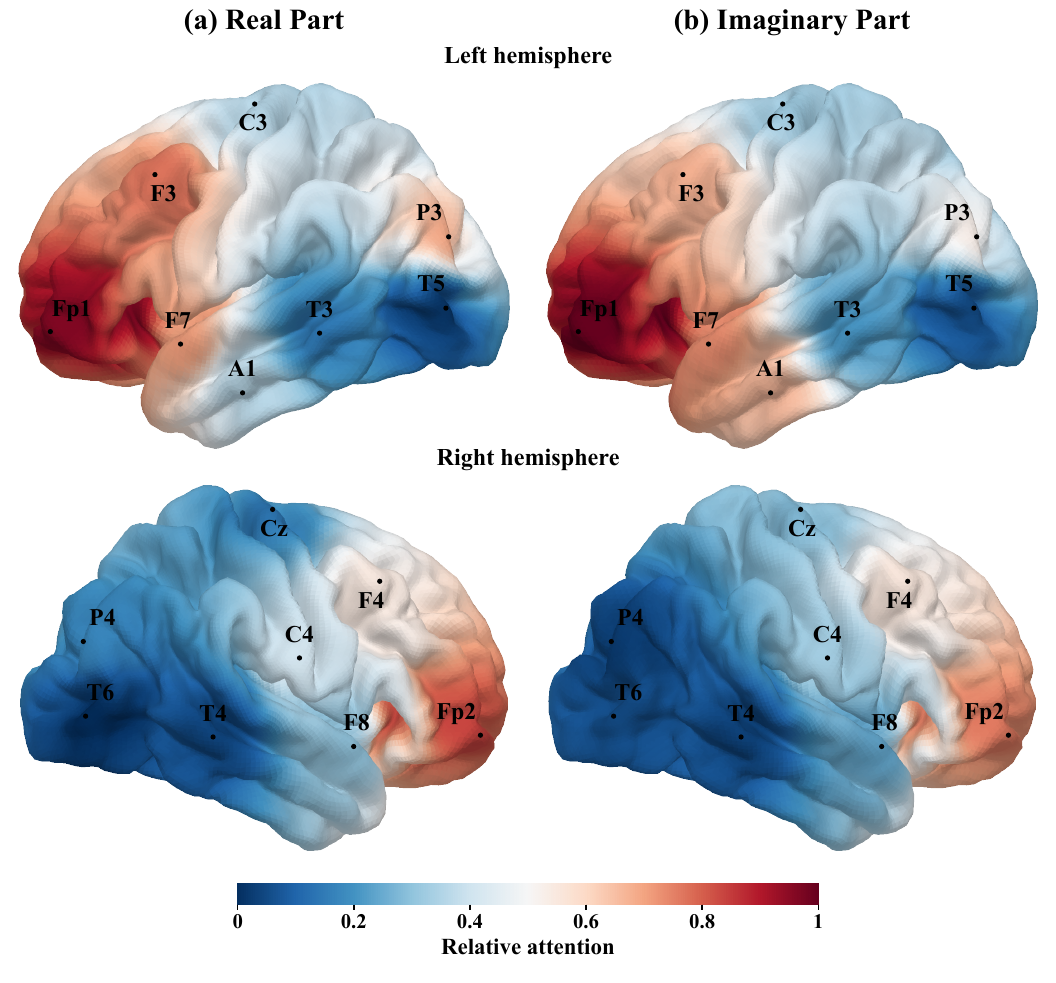}
        \caption{Mean channel-attention maps on the TUEV dataset, interpolated onto a standard cortical surface for visualization. Colors indicate relative attention weights normalized to [0, 1]. (a) and (b) show attention maps for the real and imaginary parts, respectively, with the upper and lower views depicting the left and right hemispheres.
        }
    \label{fig_tuev_attention}
\end{figure}

\subsection{\textbf{Interpretable Analysis}}
In this section, we present an explainability analysis from the perspective of clinical characteristics, specifically focusing on AD and epilepsy. For these two conditions, we detail why the feature representation of~\oursshort~performs well from two perspectives: the inner-model and outer-model views. Specifically, the reconstruction of the model serves as the outer-model perspective, while the channel attention computed from the feature representation acts as the inner-model perspective.

\subsubsection{\textbf{Inner-model View for AD}}
As described in Section~\ref{method_RSA},~\oursshort~can extract the specific spatial spectral features of AD. To further verify that the channel perception of our model is consistent with recent advanced clinical studies on AD~\cite{Roh2011Spectral,babiloni2021measures,Babiloni2006Frontal,benussi2026eeg}, we present an interpretable study from the inner-model view. Specifically, we average the attention weights of the encoder within each frequency band and spatially interpolate the resulting channel-wise scores onto a standard cortical surface according to the corresponding scalp electrode locations. Given the frequency-specific nature of EEG abnormalities in AD~\cite{Roh2011Spectral}, we therefore focus on the delta and alpha bands, which reflect two characteristic aspects of AD-related EEG slowing~\cite{babiloni2021measures}. As shown in Figure~\ref{fig_attention_input_composite}, ADFTD and APAVA exhibit similar spatial attention patterns. Specifically, in the delta band, relatively high attention scores are observed over the frontotemporal electrodes (F7 and F8) and the right occipital electrode (O2), which is broadly consistent with the previously reported alterations in frontal delta activity and the widespread enhancement of slow-wave activity in AD~\cite{Babiloni2006Frontal,benussi2026eeg}. In the alpha band, attention is predominantly concentrated over the bilateral occipital (O1 and O2) and posterior temporal (T5 and T6) regions, exhibiting spatial correspondence with the posterior alpha attenuation reported in AD~\cite{benussi2026eeg}. Furthermore, the real and imaginary components exhibit similar spatial preferences within each frequency band, despite local variations in attention magnitude. These observations suggest that the model may capture frequency-dependent spatial information associated with AD-related EEG alterations.

\begin{figure}[h]
    \centering
    \includegraphics[width=\linewidth]{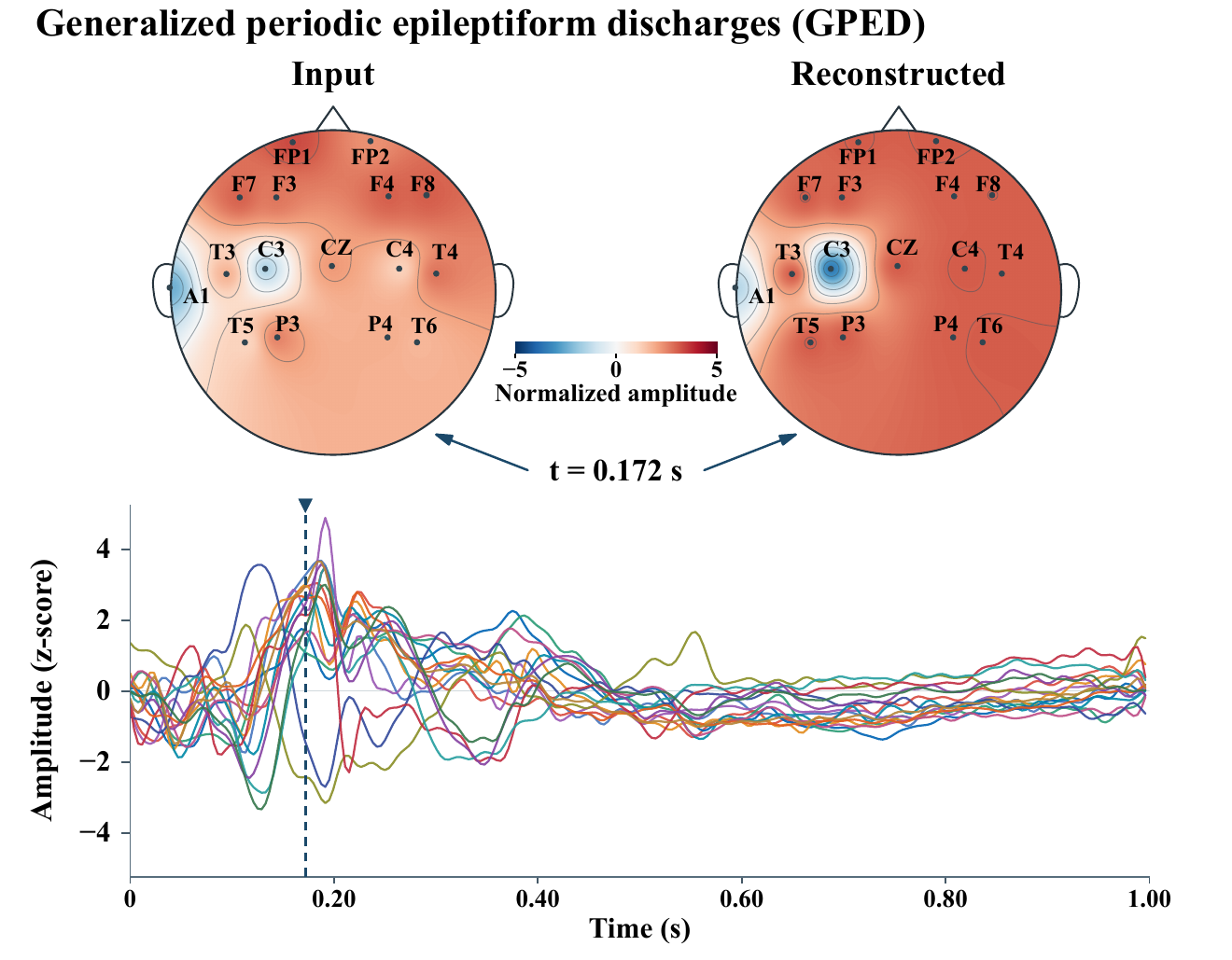}
    \caption{\textbf{Comparison of input and reconstructed EEG topographies during generalized periodic epileptiform discharges (GPED).} The butterfly plot shows 16 bipolar input channels. At 0.172 s within the annotated GPED interval, the input topography exhibits a dipole pattern that becomes more pronounced after reconstruction.
      }
    \label{fig_tuev_attention_input_composite_gped}
\end{figure}
\begin{figure}[h]
    \centering
    \includegraphics[width=\linewidth]{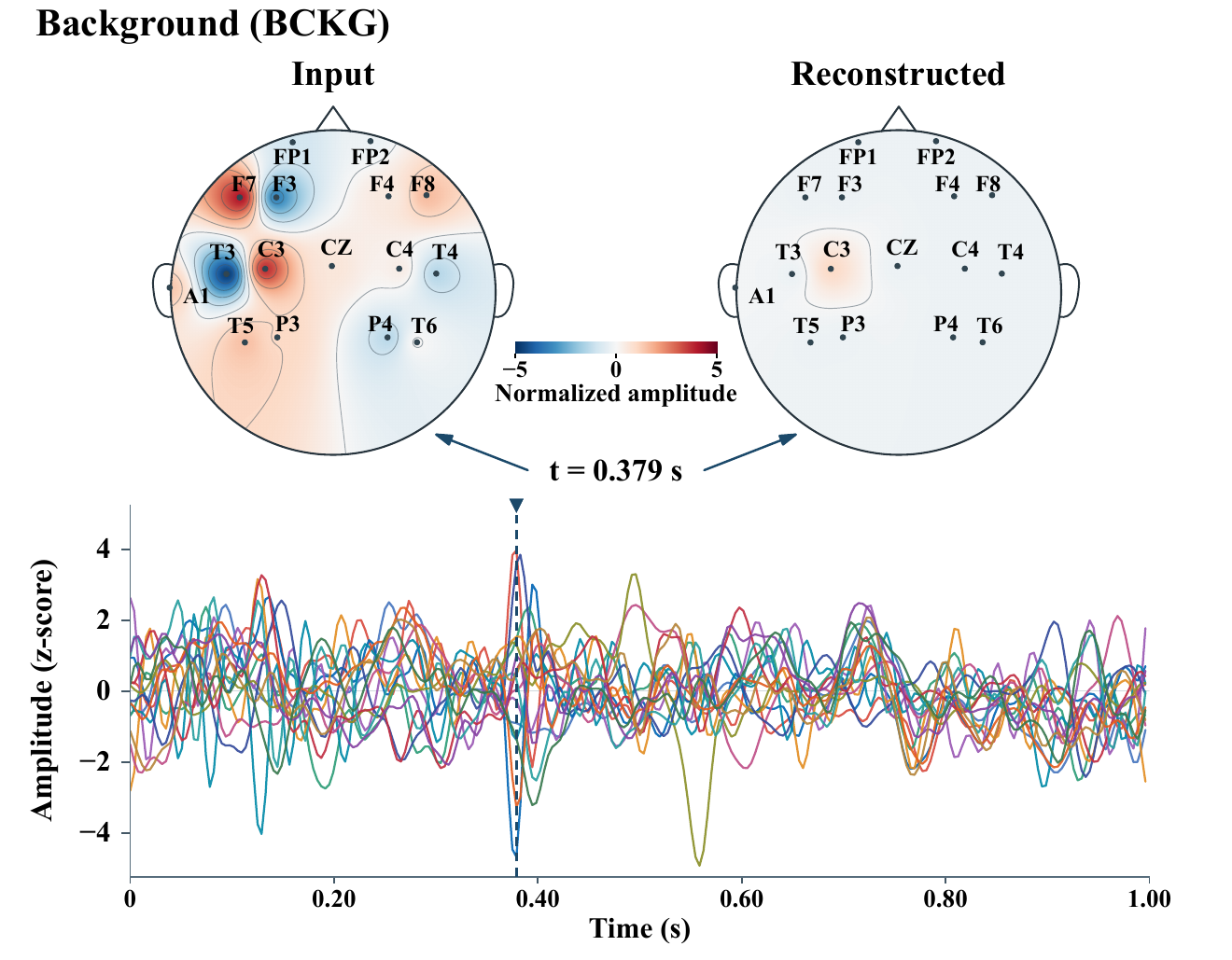}
    \caption{
    \textbf{Comparison of input and reconstructed EEG topographies during background activity (BCKG).} The butterfly plot shows 16 bipolar input channels. At 0.379 s within the BCKG-labeled segment, the input topography exhibits a dipole-like pattern that is suppressed after reconstruction.
    }
    \label{fig_tuev_attention_input_composite_bckg}
\end{figure}

\subsubsection{\textbf{Outer-model View for AD}}
\label{Outer_model_view}
Recent advanced clinical studies on AD EEG analysis have demonstrated that low-frequency components in EEG are associated with the pathogenesis and characteristics of AD~\cite{cassani2018systematic,tsolaki2014electroencephalogram}. Resting-state EEG in AD patients is characterized by generalized slowing, evidenced by elevated delta and theta power and reduced alpha power~\cite{pal2020high,babiloni2025alpha}. 
Therefore, to examine whether the asymmetric autoencoder of~\oursshort~captures these AD-related spectral characteristics, we conduct spectral analysis on two AD EEG datasets, APAVA and ADFTD. Specifically, we extract EEG segments from participants with AD in both datasets and compare the input and reconstructed signals at the O2 channel. After independently applying z-score normalization to each signal, we estimate the power spectral density (PSD) and calculate the relative power of five frequency bands over 1–40 Hz. These spectral measures are first averaged across segments within each participant and subsequently across participants in each dataset. We focus on the O2 channel because it exhibits relatively high attention weights in both the real and imaginary parts of the alpha band across the two datasets, as illustrated in Figure~\ref{fig_attention_input_composite}. The results shown in Figure~\ref{fig_ADFTD_spectral} reveal an increase in relative delta power across both datasets, accompanied by a reduction in relative alpha and higher-frequency power. This redistribution of spectral power toward lower frequencies suggests that the reconstruction accentuates features characteristic of EEG slowing. Such a pattern is broadly consistent with previous studies reporting increased slow-wave activity and attenuated alpha rhythms in patients with AD~\cite{babiloni2021measures}. These spectral comparisons between input and reconstructed signals demonstrate that~\oursshort~can extract clinically relevant characteristics of AD from an outer-model view.


\subsubsection{\textbf{Inner-model View for Epilepsy}}

Previous clinical studies have reported prominent epileptiform and periodic discharges over the frontal, frontocentral, and temporal regions in scalp EEG across different clinical populations~\cite{smith2005eeg,seneviratne2016consistent,gaspard2013similarity,sakellariou2017topography}. In addition, we analyze the distribution of electrodes in the TUEV dataset and place these electrodes on the scalp, which reveals that the frontal and anterior-temporal electrodes Fp1, Fp2, F3, and F7 are among the most frequently involved sites across the annotated bipolar derivations. To evaluate the ability of~\oursshort~to extract clinically relevant characteristics and whether these features are consistent with the true data distribution, we extract the attention weights from the first encoder layer of~\oursshort~and average them across the six frequency bands and EEG segments separately for the real and imaginary components. The resulting attention weights are jointly normalized to the range $[0,1]$ and spatially interpolated onto a standard cortical surface for visualization.

As shown in Fig.~\ref{fig_tuev_attention}, the real and imaginary components exhibit similar spatial attention patterns, with the highest attention weights concentrated over the bilateral frontal regions, particularly at Fp1 and Fp2. Elevated attention is also observed over the left frontocentral and frontotemporal regions, corresponding to F3 and F7, respectively. The spatial attention patterns of both the real and imaginary components of~\oursshort~are broadly consistent with both the distribution of frequently annotated channels in TUEV and the spatial characteristics of epileptiform and periodic discharges. These explainable studies have evidenced that the proposed~\oursshort~is able to extract clinically relevant characteristics, and explain why~\oursshort~performs so well.

\subsubsection{\textbf{Outer-model View for Epilepsy}}
As recent advanced clinical studies on epilepsy have shown, an electric dipole in EEG is a gold standard of epileptiform discharges~\cite{ZhangLiang_2025}. Therefore, we examine dipolar patterns associated with epileptiform discharges to qualitatively assess whether~\oursshort~preserves clinically relevant spatial characteristics~\cite{ZhangLiang_2025}. As shown in Figure~\ref{fig_tuev_attention_input_composite_gped} and Figure~\ref{fig_tuev_attention_input_composite_bckg}, the reconstructed signals make subtle epileptiform dipolar patterns more discernible in positive examples while attenuating spurious patterns in negative examples. Collectively, these findings suggest that the representations learned by~\oursshort~reflect disease-relevant temporal, spectral, and spatial EEG characteristics, providing qualitative support for their interpretability.

\begin{table}[t]
\centering
\caption{Ablation study of RSA and TCA on ADFTD, APAVA, and TUEV. AUROC, accuracy, and F1 are reported as mean $\pm$ standard deviation (\%); P/R denotes mean precision and recall. Higher values are better. The best and second-best mean results are highlighted in bold and underlined, respectively.}
\label{tab:module_ablation}
\scriptsize
\setlength{\tabcolsep}{2pt}
\renewcommand{\arraystretch}{1.0}
\begin{tabular}{@{}cccccc@{}}
\toprule
\textbf{RSA}
& \textbf{TCA}
& \textbf{AUROC}$(\uparrow)$
& \textbf{Accuracy}$(\uparrow)$
& \textbf{P/R}$(\uparrow)$
& \textbf{F1}$(\uparrow)$ \\
\midrule
\multicolumn{6}{c}
{\textbf{ADFTD}} \\
\midrule
$\checkmark$ & $\times$
& $65.29\pm1.01$
& $\underline{51.16\pm1.25}$
& $44.05/\underline{45.45}$
& $\underline{44.38\pm1.50}$ \\
$\times$ & $\checkmark$
& $\underline{65.53\pm1.77}$
& $50.07\pm1.54$
& $\underline{44.17}/45.35$
& $44.32\pm1.65$ \\
$\times$ & $\times$
& $64.19\pm2.14$
& $50.19\pm2.04$
& $43.35/44.82$
& $43.51\pm1.50$ \\
$\checkmark$ & $\checkmark$
& $\mathbf{71.45\pm3.29}$ & $\mathbf{56.52\pm1.30}$ & $\mathbf{51.63}/\mathbf{51.45}$ & $\mathbf{50.91\pm1.65}$ \\
\midrule
\multicolumn{6}{c}
{\textbf{APAVA}} \\
\midrule
$\checkmark$ & $\times$
& $\underline{89.35\pm3.27}$
& $\underline{80.83\pm3.03}$
& $\underline{81.05}/\underline{78.94}$
& $\underline{79.58\pm3.20}$ \\
$\times$ & $\checkmark$
& $88.94\pm3.56$
& $79.74\pm2.73$
& $80.93/78.04$
& $78.42\pm2.32$ \\
$\times$ & $\times$
& $87.43\pm3.29$
& $77.92\pm2.65$
& $78.70/77.60$
& $77.15\pm2.04$ \\
$\checkmark$ & $\checkmark$
& $\mathbf{93.77\pm1.61}$
& $\mathbf{85.15\pm1.63}$
& $\mathbf{85.81}/\mathbf{83.71}$
& $\mathbf{84.27\pm1.63}$ \\
\midrule

\multicolumn{6}{c}{\textbf{TUEV}} \\
\midrule
$\checkmark$ & $\times$
& $\underline{97.66\pm0.14}$
& $\underline{91.85\pm0.41}$
& $\underline{92.08}/\underline{91.61}$
& $\underline{91.77\pm0.43}$ \\
$\times$ & $\checkmark$
& $97.54\pm0.17$
& $91.67\pm0.78$
& $91.89/91.44$
& $91.59\pm0.82$ \\
$\times$ & $\times$
& $97.43\pm0.13$
& $90.89\pm1.03$
& $91.22/90.64$
& $90.78\pm1.10$ \\
$\checkmark$ & $\checkmark$
& $\mathbf{97.82\pm0.10}$
& $\mathbf{92.57\pm0.28}$
& $\mathbf{92.65}/\mathbf{92.42}$
& $\mathbf{92.51\pm0.29}$ \\
\bottomrule
\end{tabular}
\end{table}

\begin{figure}[tp]
    \centering
    \includegraphics[width=\linewidth]{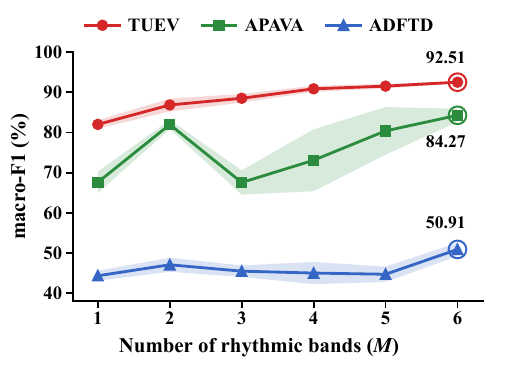}
    \caption{Sensitivity to the number of rhythmic bands $M$ on TUEV, APAVA, and ADFTD. Markers indicate mean macro-F1 scores (\%), and shaded regions represent $\pm$ standard deviation. Circled markers highlight the best configuration ($\mathbf{M=6}$), which achieves the highest mean macro-F1 score across all three datasets.}\label{figure:band_sensitivity_ablation}
\end{figure}

\begin{table}[t]
\centering
\caption{Effect of encoder depth on APAVA, TUEV, and ADFTD. AUROC, accuracy, and F1 are reported as mean $\pm$ sample standard deviation. P/R denotes mean precision and recall. $\uparrow$ indicates that higher values are better. The best and second-best means are highlighted in bold and underlined, respectively.}
\label{tab:encoder_depth_ablation}
\setlength{\tabcolsep}{4pt}
\renewcommand{\arraystretch}{1.05}
\resizebox{\columnwidth}{!}{%
\begin{tabular}{@{}ccccc@{}}
\toprule
\textbf{Depth} & \textbf{AUROC (\%)} $\uparrow$ & \textbf{Accuracy (\%)} $\uparrow$ & \textbf{P/R (\%)} $\uparrow$ & \textbf{F1 (\%)} $\uparrow$ \\
\midrule
\multicolumn{5}{c}{\textbf{APAVA (2-class)}} \\
\midrule
1 & $85.78{\pm}4.82$ & $76.10{\pm}4.24$ & $78.02/72.55$ & $73.24{\pm}4.76$ \\
\textbf{2} & $\mathbf{93.77{\pm}1.61}$ & $\mathbf{85.15{\pm}1.63}$ & $\mathbf{85.81}/\mathbf{83.71}$ & $\mathbf{84.27{\pm}1.63}$ \\
3 & $88.42{\pm}7.33$ & $76.43{\pm}7.97$ & $78.64/72.85$ & $73.46{\pm}9.08$ \\
4 & $\underline{91.96{\pm}2.24}$ & $\underline{81.90{\pm}2.52}$ & $\underline{83.39}/\underline{79.36}$ & $\underline{80.27{\pm}3.01}$ \\
\midrule
\multicolumn{5}{c}{\textbf{TUEV (2-class)}} \\
\midrule
1 & $96.95{\pm}0.21$ & $89.31{\pm}0.96$ & $90.00/88.86$ & $89.12{\pm}1.03$ \\
\textbf{2} & $\mathbf{97.82{\pm}0.10}$ & $\mathbf{92.57{\pm}0.28}$ & $\mathbf{92.65}/\mathbf{92.42}$ & $\mathbf{92.51{\pm}0.29}$ \\
3 & $97.46{\pm}0.08$ & $\underline{91.46{\pm}0.50}$ & $\underline{91.69}/\underline{91.22}$ & $\underline{91.37{\pm}0.53}$ \\
4 & $\underline{97.54{\pm}0.04}$ & $91.36{\pm}0.65$ & $91.65/91.11$ & $91.27{\pm}0.70$ \\
\midrule
\multicolumn{5}{c}{\textbf{ADFTD (3-class)}} \\
\midrule
1 & $\underline{65.54{\pm}1.14}$ & $50.50{\pm}1.52$ & $\underline{44.46}/45.27$ & $\underline{44.62{\pm}1.36}$ \\
2 & $65.43{\pm}1.14$ & $\underline{51.49{\pm}1.65}$ & $43.68/\underline{45.30}$ & $43.92{\pm}1.46$ \\
\textbf{3} & $\mathbf{71.45{\pm}3.29}$ & $\mathbf{56.52{\pm}1.30}$ & $\mathbf{51.63}/\mathbf{51.45}$ & $\mathbf{50.91{\pm}1.65}$ \\
4 & $65.41{\pm}3.02$ & $49.70{\pm}2.59$ & $43.70/44.41$ & $43.79{\pm}2.95$ \\
\bottomrule
\end{tabular}%
}
\end{table}

\begin{figure}[h]
    \centering
    \includegraphics[width=\linewidth]{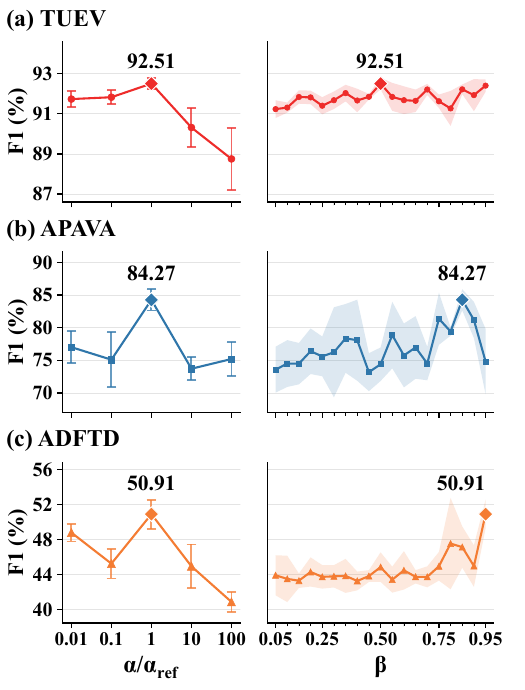}
    \caption{Sensitivity Analysis of $\alpha$ and $\beta$ in (a) TUEV, (b) APAVA and (c) ADFTD. In the \(\alpha\) sweep, \(\beta\) is held fixed at 0.50, 0.85, and 0.95 for TUEV, APAVA, and ADFTD, respectively, with \(\alpha_{\mathrm{ref}}=5\). In the \(\beta\) sweep, \(\alpha\) is held fixed at 5 for all datasets.  }\label{fig_alpha}
\end{figure}

\begin{figure}[tp]
    \centering
    \includegraphics[width=\linewidth]{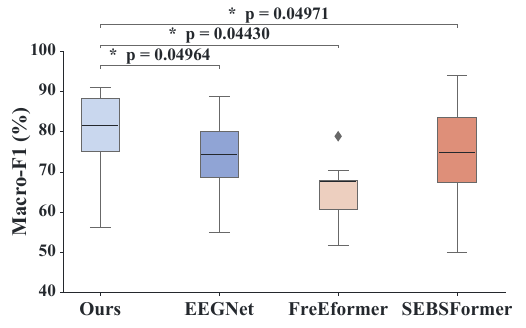}
    \caption{Macro-F1 differences between four models. The center line in each box marks the median. The boxes extend from the lower quartile to the upper quartile. The diamond marks an observation more than 1.5 interquartile ranges above the upper quartile or below the lower quartile. Comparisons between the models are made using the corrected resampled t-test ($\ast\ast\ast$ if $p < 0.001$, $\ast\ast$ if $p < 0.01$, $\ast$ if $p < 0.05$, n.s. if no statistical significance is found). P-values: 0.04964 (~\oursshort~vs. EEGNet), 0.04430 (~\oursshort~vs. FreEformer), 0.04971 (~\oursshort~vs. SEBSFormer).}\label{fig_sensitive}
\end{figure}

\subsection{\textbf{Ablation Studies}}

\label{sec_ablation_study}
In this section, we present the ablation studies for the proposed RSA and TCA mechanisms in~\oursshort. Specifically, these studies comprise two parts: the ablation on frequency-band configuration and the investigation of the contributions of RSA and TCA.

\subsubsection{\textbf{Ablation on Frequency-band Configuration}}
For advanced frequency-band EEG analysis, the EEG spectrum is conventionally partitioned into six canonical bands~\cite{prabhu2024abnormal,babiloni2016classification,aydore2023epilepsy}: $\delta$ (1--4 Hz), $\theta$ (4--8 Hz), $\alpha$ (8--13 Hz), low-$\beta$ (13--20 Hz), high-$\beta$ (20--30 Hz), and $\gamma$ (30--40 Hz). Since activity above this range is increasingly contaminated by muscle artifacts~\cite{mivalt2013muscle}, we follow these works and limit the spectrum to 40 Hz.
In this part, we conduct ablation studies to evaluate the effect of the frequency-band configuration on the proposed RSA and TCA mechanisms. Specifically, on the ADFTD, APAVA, and TUEV datasets, we examine how spectral coverage affects the performance of~\oursshort{}. Given the spectral slowing associated with AD~\cite{abasolo2006entropy}, we progressively increase $M$ by adding frequency bands from low to high frequencies, and apply the same evaluation protocol to TUEV for consistency.
As shown in Fig.~\ref{figure:band_sensitivity_ablation}, the best performance is achieved when $M=6$, indicating that broader spectral coverage is beneficial and incorporating the full set of frequency bands provides complementary rhythm-specific information. 

\subsubsection{\textbf{Contributions of RSA and TCA}} With the six-band configuration as the reference, we further
examined the individual contributions of RSA and TCA.
The RSA-only variant retains all six encoder bands while
reducing the decoder's high-dimensional feature space from
six channels to one. Conversely, the TCA-only variant
replaces the encoder's six-band partition with a single
broadband interval spanning 1--40 Hz while retaining the
six-channel feature space in the decoder.
The variant with both components ablated combines the
single-band encoder with the single-channel decoder. The results in Table~\ref{tab:module_ablation} show that removing either module will reduce the performance, further confirming the positive contributions of RSA and TCA.

\subsection{\textbf{Robustness and Sensitivity Analysis}}
In this section, we detail the influence of hyper-parameters on~\oursshort, which are applied in the aforementioned studies from Section~\ref{sec_compare} to Section~\ref{sec_ablation_study}. Additionally, we conduct a statistical significance analysis for the APAVA dataset, which contains only four subjects in the test split; consequently, the performance of the model may be sensitive to this particular split.

\subsubsection{\textbf{Sensitivity Analysis of the Number of Encoder Layers}}
\label{encoder_layer}
We investigate the effect of encoder depth by varying the number of encoder layers $J$ from 1 to 4. This range is chosen to cover the spectrum from a single-layer encoder, which serves as a minimal baseline that isolates the contribution of the proposed RSA and TCA mechanisms, to a depth at which the capacity clearly exceeds what is typically sufficient for EEG signals with limited training data. Indeed, most EEG transformers adopt shallow architectures, commonly stacking two to four encoder layers~\cite{song2022eeg}, as deeper models tend to overfit the small-scale, subject-imbalanced datasets that characterize clinical EEG analysis. As shown in Table~\ref{tab:encoder_depth_ablation}, the best performance is achieved with three encoder layers on ADFTD and two encoder layers on both APAVA and TUEV. This depth preference aligns with our expectations: on the relatively large but noisy TUEV dataset and the two-class APAVA dataset, a two-layer encoder already provides sufficient representational capacity, whereas the more challenging three-class ADFTD dataset benefits from the additional depth to model more discriminative spectral--spatial interactions.

\subsubsection{\textbf{Sensitivity Analysis for Objective Function Parameters}} 
\label{alpha and beta}
We investigate the sensitivity of model performance to $\alpha$ and $\beta$, the coefficients weighting the individual terms in our composite loss function. Since the absolute scale of these coefficients determines how strongly each objective contributes to the optimization, we sweep them over a wide range to cover regimes where each term dominates, is balanced against, or is negligible relative to the others~\cite{kendall2018multi}. Specifically, the value of $\beta$ ranges from 0.05 to 0.95 in increments of 0.05, while $\alpha$ ranges over four orders of magnitude from $5\times10^{-2}$ to $5\times10^{2}$. As shown in Figure~\ref{fig_alpha}, the best performance is obtained with $\alpha = 5$ on all datasets, while the optimal values of $\beta$ are 0.95 for ADFTD, 0.85 for APAVA, and 0.5 for TUEV. The consistent optimum of $\alpha$ across datasets suggests that the reconstruction constraint may have a dataset-agnostic scale, supporting the use of a single fixed weight across the evaluated clinical populations. In contrast, the dataset-dependent optimum of $\beta$ may reflect differences in the signal characteristics relevant to each task. Sustained rhythmic alterations in AD-related EEG may benefit from a larger spectral reconstruction coefficient. For TUEV, which also involves transient waveform abnormalities, a more balanced combination of spectral matching and sensitivity-guided reconstruction may provide complementary supervision for temporal and spectral characteristics. These findings suggest that auxiliary reconstruction may shape a trade-off between preserving input structure and learning discriminative representations, while the relative weighting of the reconstruction terms may guide the encoder toward temporal–spectral properties relevant to the target task.

\subsubsection{\textbf{Statistical Significance Analysis for APAVA}} 
The fixed APAVA test set contains only four participants, so model comparisons may be sensitive to the choice of test subjects. To quantify our model’s advantage over the baselines across subject-level splits while accounting for dependence induced by repeated sampling, we compare their macro-F1 scores using the corrected resampled t-test~\cite{nadeau2003inference}. We retain the
validation set described in Section~\ref{sec_dataset_description} and generate ten random splits of the remaining participants. In each split, four participants are assigned to the test set and the rest to the
training set.

We compare~\oursshort~with the best-performing baseline from time-domain models, frequency-domain models, and time–frequency models. For each subject-independent split, all models are trained using the same five random seeds \{41, 141, 241, 341, 441\} and the checkpoint is selected by validation macro-F1. Each model's split-level score is the mean test macro-F1 over the five seeds. Figure~\ref{fig_sensitive} compares the distributions of macro-F1 scores across the ten splits and reports the p-values.

\section{Conclusion}
We presented~\oursshort, an asymmetric framework that
couples rhythm-aware spectral encoding with auxiliary
temporal reconstruction for EEG representation learning.
Its TFC objective combines spectral reconstruction with
SGR, which assigns additional penalties to error directions
sensitive to temporal and spectral dispersion.
A local theoretical analysis characterizes the effect
of this constraint on the time--frequency uncertainty
product.
Experiments on APAVA, TUEV, and ADFTD demonstrate improved
classification performance over the evaluated baselines,
with ablation studies supporting the contributions of
the architecture and reconstruction objective.
These results support sensitivity-guided reconstruction
as an auxiliary learning objective for EEG classification
tasks with different temporal and spectral characteristics.

\bibliographystyle{IEEEtran}
\bibliography{main}

\newpage
\begin{IEEEbiography}[{\includegraphics[
    width=1in,
    height=1.25in,
    clip,
    keepaspectratio
]{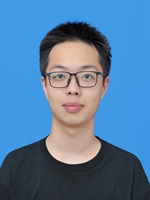}}]{Xinyuan Hu} is currently pursuing the M.S. degree in artificial intelligence with
the College of Automation, Northwestern Polytechnical University, Xi’an, China. His research interests
include medical imaging, neurophysiological signal processing and artificial intelligence.

\end{IEEEbiography}

\begin{IEEEbiography}[{\includegraphics[
    width=1in,
    height=1.25in,
    clip,
    keepaspectratio
]{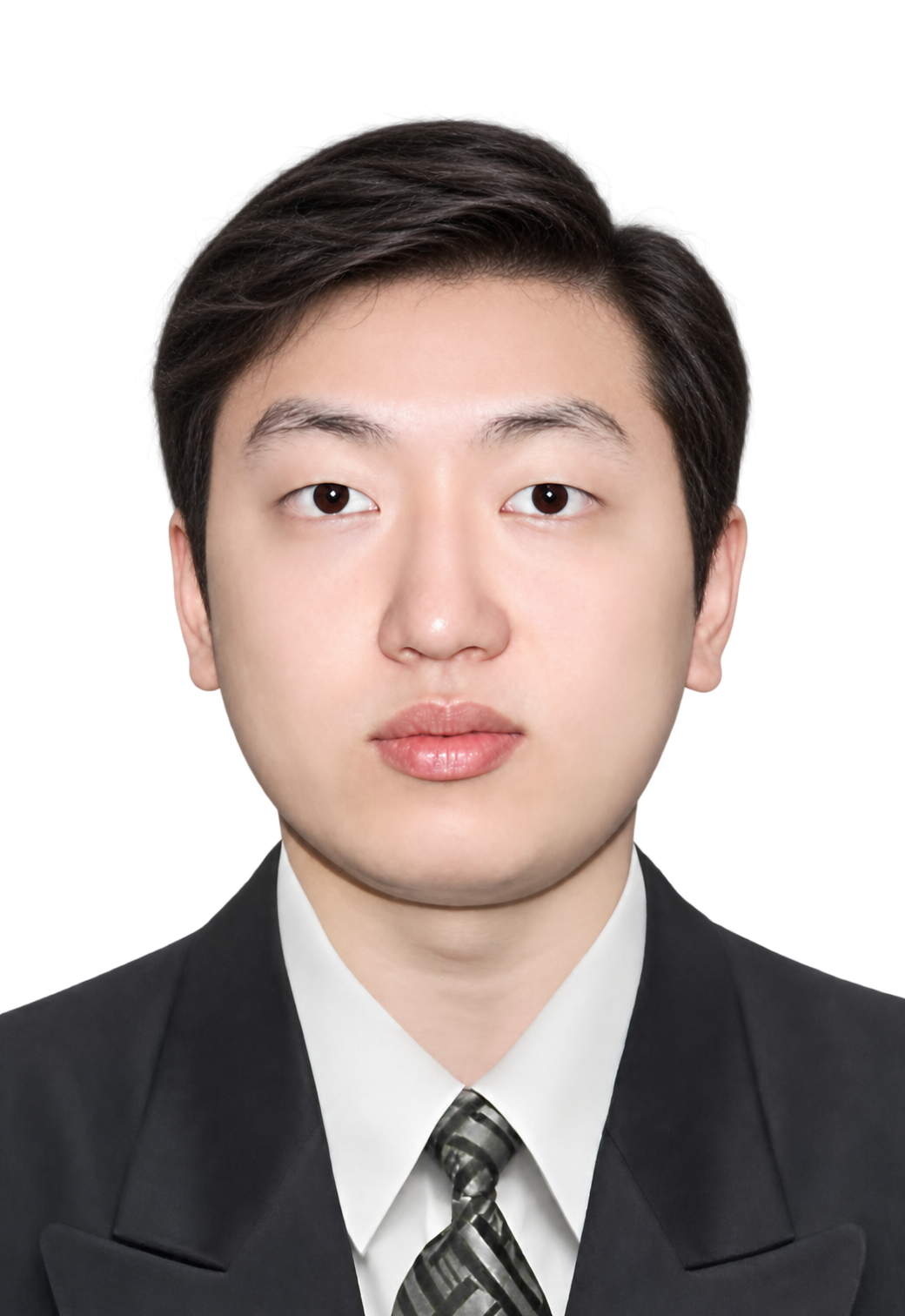}}]{Liang Zhang}
received the B.S. degree in computer science and technology from
Northeastern University, China, in 2022, and the M.S. degree in
artificial intelligence from Anhui University, China, in 2025.
He is currently pursuing the Ph.D. degree in pattern recognition and
intelligent systems at Northwestern Polytechnical University,
Xi'an, China.
His research interests include medical image analysis,
neurophysiological signal processing, multimodal representation
learning, and intelligent computer-aided diagnosis.
His work has appeared in \textit{IEEE JBHI} and \textit{IEEE BIBM}.
\end{IEEEbiography}

\begin{IEEEbiography}[{\includegraphics[
    width=1in,
    height=1.25in,
    clip,
    keepaspectratio
]{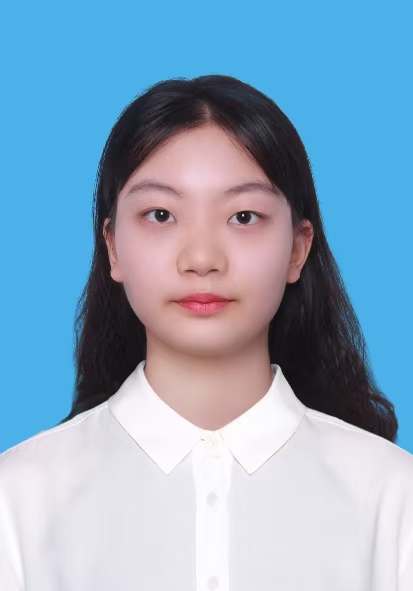}}]{Han Zhang}
is currently pursuing the Ph.D. degree in Control Science and Engineering with the College of Automation, Northwestern Polytechnical University, Xi'an, China. She received the bachelor's degree in Automation from Harbin Engineering University, Harbin, China, in 2026. Her research interests include medical image analysis, deep learning, multimodal learning, artificial intelligence, and pattern recognition.
\end{IEEEbiography}

\begin{IEEEbiography}[{\includegraphics[
    width=1in,
    height=1.25in,
    clip,
    keepaspectratio
]{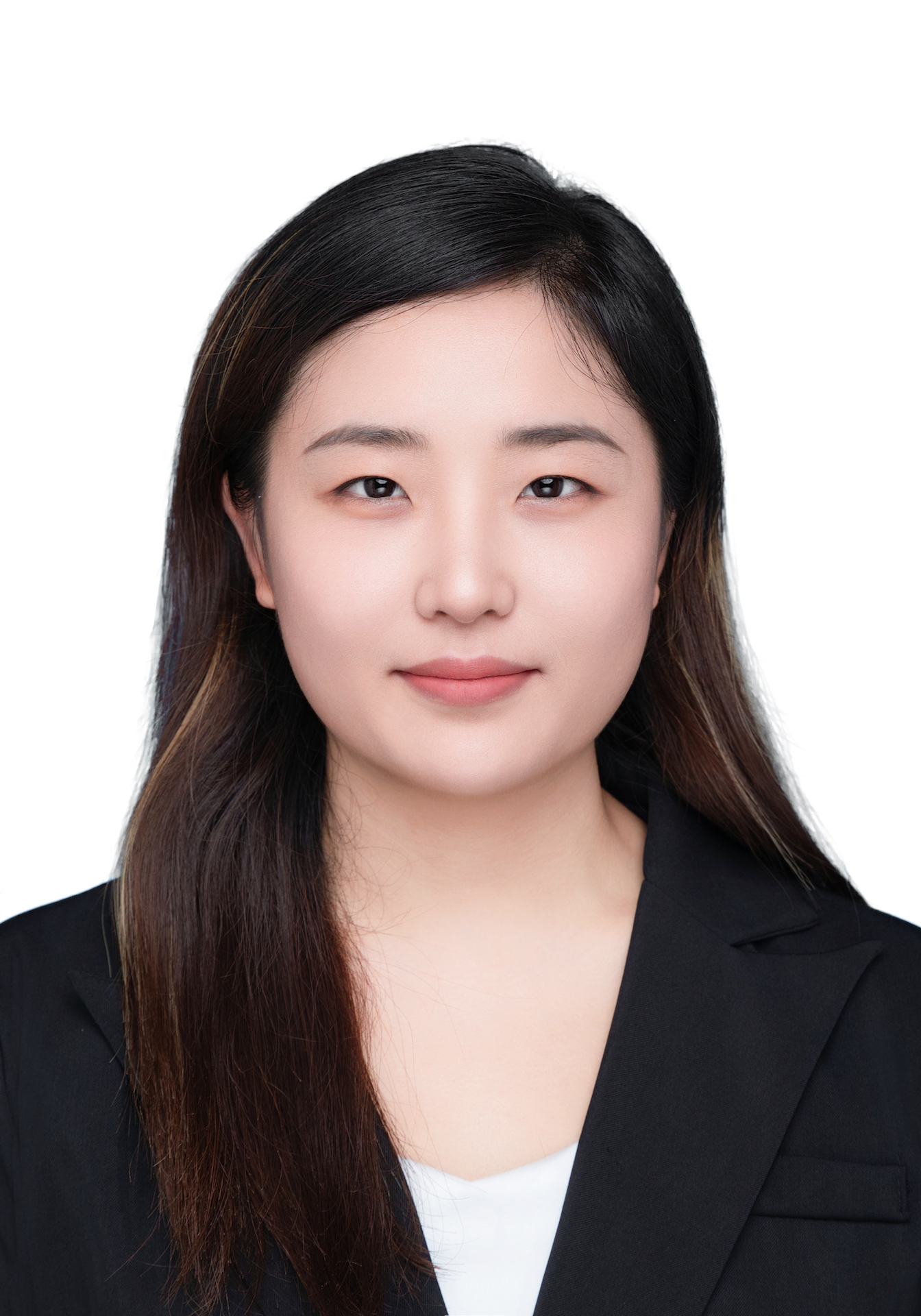}}]{Bingxue Du}
received the M.S. degree from the University of Chinese Academy
of Sciences, Beijing, China, in 2020, and the Ph.D. degree from
Northwestern Polytechnical University, Xi'an, China, in 2024.
Her research interests include bioinformatics, graph representation
learning, multimodal learning, and spatial multi-omics analysis.
She has published more than 10 papers in international
journals and conference proceedings, including \textit{Drug Discovery Today}, \textit{Bioinformatics},
\textit{ISMB}, and \textit{RECOMB}.
\end{IEEEbiography}

\begin{IEEEbiography}[{\includegraphics[
    width=1in,
    height=1.25in,
    clip,
    keepaspectratio
]{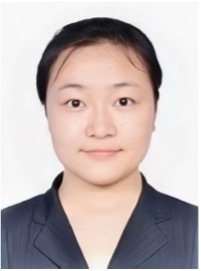}}]{Bei Zhu}
is currently a Postdoctoral Researcher with Northwestern Polytechnical University, Xi’an, China. She received the Ph.D. degree from Northwestern Polytechnical University in 2026. Her primary research interests include deep learning and its applications in drug discovery and medical image computing.
\end{IEEEbiography}

\begin{IEEEbiography}[{\includegraphics[
    width=1in,
    height=1.25in,
    clip,
    keepaspectratio
]{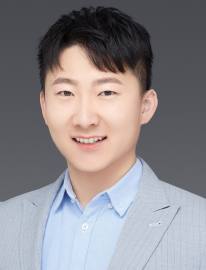}}]{Xuehao Gao}
is an Associate Professor with Northwestern Polytechnical University,
Xi'an, China.
He received the Ph.D. degree from the National Key Laboratory of
Human-Machine Hybrid Augmented Intelligence, Xi'an Jiaotong University,
in 2024.
His research interests include computer vision and pattern recognition.
He has published papers in \textit{IEEE TPAMI}, \textit{IEEE TIP}, \textit{IEEE TVCG}, \textit{CVPR},
and other leading venues.
\end{IEEEbiography}

\begin{IEEEbiography}[{\includegraphics[
    width=1in,
    height=1.25in,
    clip,
    keepaspectratio
]{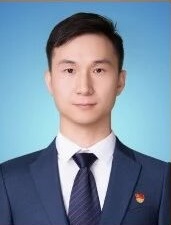}}]{Tao Wei}
is with the College of Automation, Northwestern Polytechnical University, Xi'an, China. His research interests include computer vision, intelligent perception, and 3D scene analysis.
\end{IEEEbiography}

\begin{IEEEbiography}[{\includegraphics[
    width=1in,
    height=1.25in,
    clip,
    keepaspectratio
]{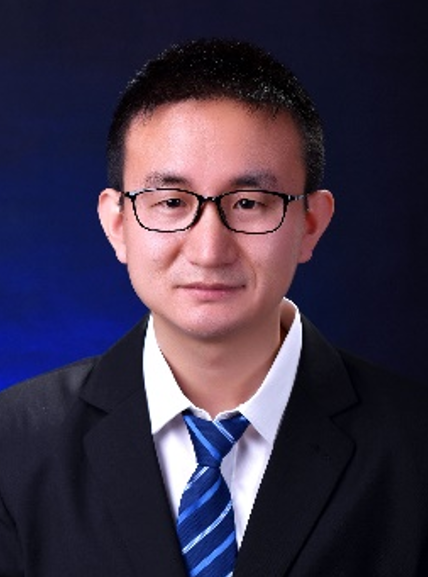}}]{Shijie Zhao}
is a Professor and doctoral supervisor with the College of Automation,
Northwestern Polytechnical University, Xi'an, China.
He received the B.S. and Ph.D. degrees there in 2011 and 2016 and
conducted joint doctoral research at the University of Georgia under
Prof. Tianming Liu from 2013 to 2015.
He was selected for a national young talent program and served as an
Area Chair for MICCAI 2022.
His research covers brain disease analysis, medical imaging,
multimodal learning, and artificial intelligence.
He has published more than 40 papers in leading venues and led NSFC
projects, including the Excellent Young Scientists Fund and a key
Joint Fund project.
\end{IEEEbiography}

\begin{IEEEbiography}[{\includegraphics[
    width=1in,
    height=1.25in,
    clip,
    keepaspectratio
]{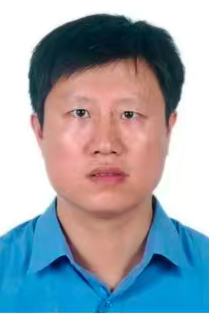}}]{Junwei Han}
(\textit{Fellow, IEEE}) received the B.S., M.S., and Ph.D. degrees in
pattern recognition and intelligent systems from Northwestern
Polytechnical University, Xi'an, China, in 1999, 2001, and 2003,
respectively.
From 2003 to 2010, he was a Research Fellow with Nanyang Technological
University, Singapore; The Chinese University of Hong Kong, Hong Kong;
Dublin City University, Dublin, Ireland; and the University of Dundee,
Dundee, U.K.
He is currently a Professor with Northwestern Polytechnical University.
His research interests include computer vision and brain imaging analysis.
Dr. Han is an Associate Editor for the \textit{IEEE Transactions on Pattern
Analysis and Machine Intelligence} and the \textit{IEEE Transactions on Multimedia}.
\end{IEEEbiography}


\end{document}